\pdfoutput=1

\documentclass[11pt,a4paper]{elsarticle}

\usepackage[T1]{fontenc}
\usepackage[utf8]{inputenc}
\usepackage{lmodern}
\usepackage{microtype}
\usepackage[margin=2.5cm]{geometry}

\usepackage{amsmath,amssymb}
\usepackage{bm}
\usepackage{graphicx}
\usepackage{booktabs}
\usepackage{xcolor}

\usepackage[font=small,labelfont=bf,labelsep=period]{caption}
\usepackage[hidelinks]{hyperref}
\hypersetup{
  pdftitle={PurCA: a physics-based generative model for cardiac digital twins},
  pdfauthor={Francisco Sahli Costabal, Simone Pezzuto}
}
\usepackage[nameinlink,capitalise,noabbrev]{cleveref}

\biboptions{sort&compress}

\makeatletter\def\ps@pprintTitle{\let\@oddhead\@empty\let\@evenhead\@empty\def\@oddfoot{\hfil\thepage\hfil}\let\@evenfoot\@oddfoot}\makeatother

\usepackage{longtable}
\providecommand{\botrule}{\bottomrule}
\usepackage{multirow}
\usepackage{tabularx}
\newcommand{\suppsec}[2]{\refstepcounter{section}\label{#2}\section*{Supplementary Note~\thesection: #1}}
\newcommand{\suppcapA}{Synthetic conditioning study: what each measurement adds to the ECG. 150 patients (25 per condition, normal, LBBB and RBBB, and sex) are drawn from the physics-based variational autoencoder, simulated in full and given real MIMIC-IV beat-to-beat noise. The residuals of the individual beats of one held-out MIMIC-IV recording around its median beat are added to the simulated ECG, one residual per beat, and the noisy beats are filtered, aligned and median-averaged by the same pipeline as a recorded ECG. Each is fitted by Hamiltonian Monte Carlo in the autoencoder's latent space (effective ECG sample size 12, 16 chains, QRS-duration term), adding measurements cumulatively from left to right: the ECG with sex, then height and weight (body), the echocardiographic LV end-diastolic diameter, septal and posterior wall thickness in mm with the published echocardiographic bias (echo), the heart shape and the torso shape. (a) Absolute error of the posterior mean against the truth, per parameter group, in prior standard deviations: median over the 150 patients and the group's parameters. (b) Posterior-to-prior standard deviation of the same groups, median as in (a). (c) Activation-time error of the best fit against the truth for 30 patients (10 per condition), each fit re-simulated in full on its own fitted heart and compared on the atlas template: median (line) and interquartile range (shaded). Dotted, the floor set by meshing alone, the error from rebuilding a heart from its own parameters and simulating it again (1.9--2.3 ms). (d) One synthetic normal woman: the true activation map and the best fit at each rung, each on its own fitted heart, with its activation error. (e) The same patient's ECG, leads I, II and V1--V6: the noisy target (grey) and the surrogate ECG of each rung's best fit (black), with its normalised RMS error. Left, the target and the clean simulation. ECG paper with small squares of 20 ms $\times$ 0.1 mV and one amplitude scale for all leads.}
\newcommand{\suppcapC}{External validation on PTB-XL (7,068 ECGs, one per patient), fitted with the ECG, sex and machine QRS duration and without the diagnosis. (a) Fitted LV--RV activation delay by the cardiologists' diagnosis, with the number of ECGs under each label. Boxes show the median and interquartile range, whiskers extend to 1.5 times the interquartile range, and outliers are not shown. (b) Receiver operating characteristic of the fitted delay for complete LBBB against complete RBBB (AUC 0.996); diagonal, chance. (c) Length of the LV trunk and of the second LV fascicle in LAFB and LPFB against normal ECGs. (d) LV wall thickness and heart size in LVH against normal ECGs.}

\begin{document}

\begin{frontmatter}

\title{PurCA: a physics-based generative model for cardiac digital twins}

\author[aff1,aff2,aff3]{Francisco Sahli Costabal\corref{cor1}}
\ead{fsahlic@uc.cl}

\author[aff4,aff5]{Simone Pezzuto\corref{cor1}}
\ead{simone.pezzuto@unitn.it}

\cortext[cor1]{Corresponding authors}

\affiliation[aff1]{
  organization={Department of Mechanical and Metallurgical Engineering,
                School of Engineering,
                Pontificia Universidad Cat\'olica de Chile},
  city={Santiago},
  country={Chile}
}
\affiliation[aff2]{
  organization={Institute for Biological and Medical Engineering,
                Schools of Engineering, Medicine and Biological Sciences,
                Pontificia Universidad Cat\'olica de Chile},
  city={Santiago},
  country={Chile}
}
\affiliation[aff3]{
  organization={Millennium Institute for Intelligent Healthcare Engineering,
                iHEALTH},
  city={Santiago},
  country={Chile}
}
\affiliation[aff4]{
  organization={Laboratory of Mathematics for Biology and Medicine,
                Department of Mathematics, University of Trento},
  city={Trento},
  country={Italy}
}
\affiliation[aff5]{
  organization={Euler Institute, Universit\`a della Svizzera italiana},
  city={Lugano},
  country={Switzerland}
}

\begin{abstract}
Cardiac digital twins promise to transform cardiovascular care, but their widespread adoption is limited by the need for advanced imaging and computationally intensive patient-specific calibration. Here we present PurCA, a physics-based generative model for accurate, scalable and genuinely multimodal cardiac digital twins. Using more than three million curated, high-fidelity ventricular simulations, PurCA embeds a mechanistic model within a variational autoencoder, learning a joint distribution of cardiac anatomy and electrophysiology from more than half a million clinical ECGs. PurCA generates patient-specific distributions of digital twins conditioned on any combination of supported clinical measurements, from routine ECGs, echocardiography and chest X-rays to magnetic resonance and computed tomography imaging. In seven patients undergoing cardiac resynchronisation therapy, left ventricular activation inferred without imaging agreed with invasive electroanatomical maps comparably to that obtained using the true anatomy (mean correlations of 0.68 and 0.73, respectively). PurCA further enables the simulation of paced ECGs using the physiology inferred before pacemaker implantation. Across 125,475 patients, the inferred physical parameters provide mechanistically interpretable biomarkers of cardiac and non-cardiac disease, including physiological signatures detectable years before clinical diagnosis. PurCA makes cardiac digital twins accessible from clinical measurements, bridging the gap between large clinical databases and personalised mechanistic models.

\end{abstract}

\end{frontmatter}

\section{Introduction}\label{sec:intro}
A digital twin is a computational model of a specific physical system that is kept consistent with measurements from that system and used to predict its behaviour \cite{glaessgen2012digitaltwin, nas2024digitaltwins}. Originally formalised for aerospace applications to anticipate damage and plan maintenance, the concept has since spread to manufacturing and other branches of engineering and, more recently, to medicine \cite{tao2019digitaltwin}. A cardiac digital twin couples a mechanistic model of the heart with patient-specific clinical data \cite{corralacero2020digitaltwin, niederer2019models,trayanova2024heartrhythm, laubenbacher2024medicine}. Models of cardiac electrophysiology in particular have reached considerable maturity, from the action potential of individual cells to the body-surface ECG obtained from organ- and body-scale simulations. Alongside these modelling advances, improvements in computational efficiency through eikonal models and advances in hardware, such as GPUs, have enabled body-scale simulations in near real time~\cite{schrotter2026}. Importantly, the parameters of a mechanistic model, such as tissue conduction velocities or the sites of earliest ventricular activation, are physical and physiological quantities that, once inferred, can help with the clinical interpretation of non-invasive signals. The models can also be adapted to simulate the response to treatment, enabling the optimisation of personalised interventions. Patient-specific models of cardiac electrophysiology have been used to stratify the risk of arrhythmia after myocardial infarction~\cite{arevalo2016risk} and to guide the ablation of ventricular tachycardia \cite{prakosa2018vt} and persistent atrial fibrillation \cite{boyle2019af}, and are moving towards clinical translation \cite{trayanova2024physrev}.

Acquiring the data and calibrating cardiac digital twins, however, remains costly. The anatomy usually comes from high-resolution magnetic resonance imaging (MRI) or computed tomography (CT), with the images segmented and the resulting anatomy meshed into a patient-specific geometry. In some cases, the electrical substrate is then calibrated against clinical recordings such as the electrocardiogram (ECG) or invasive electroanatomical maps \cite{gillette2021framework,pezzuto2021reconstruction,camps2021inference,lopezperez2015threedimensional}. High-quality imaging is not as common as one might expect. The availability of cardiac MRI varies considerably across geographical regions, with an estimated 50 to 85 examinations per million inhabitants per year in Latin America \cite{parwani2023scmr}, compared with about 1,700 per million in the United Kingdom \cite{keenan2021regional}. In contrast, an estimated 300 million ECGs are recorded worldwide each year \cite{hannun2019arrhythmia,holst1999}. Echocardiography, the most widely used cardiac imaging modality, accounts for more than two million examinations annually in the United Kingdom, about 30,000 per million inhabitants \cite{bse2024strategy,colebourn2024roadmap}. Chest radiography is more widespread still, with approximately 130,000 examinations per million inhabitants in England in 2023-2024 \cite{nhs2024imaging}.

Regarding model calibration, there are two main difficulties. First, the computational cost of exploring a large parameter space (tens to hundreds of parameters) is high, as this is still largely done without the use of gradient information, except in specific situations. In general, inference over many parameters may require several thousand model evaluations: even with a real-time forward model, calibration may take several minutes to hours \cite{camps2021inference,pezzuto2021reconstruction,gillette2021framework}. Second, parameters cannot generally be uniquely identified from standard measurements of a single patient: different combinations of anatomy and conduction properties can produce nearly indistinguishable ECGs \cite{pezzuto2021reconstruction,camps2021inference}. Physiologically implausible or unlikely combinations of parameters could be excluded or penalised through an informative prior, thereby reducing uncertainty in the inferred models. In practice, however, specifying such a prior is challenging, as both the population variability of individual physiological parameters and their interdependencies are poorly characterised. For instance, the topology and interindividual variability of the cardiac Purkinje network, a fundamental component of ventricular electrophysiology, remain incompletely characterised in humans. Calibrating a model to a single 12-lead ECG, potentially affected by baseline wander, electrode misplacement and beat-to-beat variability, without accounting for this lack of identifiability may lead to unreliable predictions. Assessing the uncertainty in the inferred parameters is therefore critical for the clinical deployment of cardiac digital twins, but remains computationally expensive with existing methodologies and is rarely done \cite{mirams2016uncertainty,alvarezbarrientos2025purkinje,bergantin2026crt}. Not surprisingly, cardiac twins have mostly been built one patient at a time, in cohorts of tens to hundreds \cite{niederer2021scaling}. Machine-learning pipelines have recently scaled this process to a few thousand twins from the UK Biobank \cite{qian2025ukb}, although only for participants with cardiac MRI.

The transition from artisanal to industrial twins \cite{niederer2021scaling} requires digital twins that can be constructed from the data available for each patient, with uncertainty that reflects what those data leave undetermined. Such twins must also be inexpensive enough to build for every patient in a hospital system. Virtual cohorts of cardiac anatomies and simulated ECGs \cite{strocchi2020cohort,rodero2021ssm,gillette2023medalcare} and precomputed populations used as Bayesian priors \cite{shelly2026accelerating} are steps in this direction, although their physiological variability is not yet learned from real patients at scale. Generative models offer a path to learn such variability from data. Variational autoencoders \cite{kingma2014vae}, generative adversarial networks \cite{goodfellow2014gan} and diffusion models \cite{ho2020ddpm,rombach2022ldm} learn the distributions of images, text and physiological signals, and have been used to synthesise realistic ECGs \cite{thambawita2021deepfake} and cardiac anatomies \cite{beetz2022vmae,qiao2023cheart}. Deep networks trained on large ECG archives also detect arrhythmias and structural disease \cite{hannun2019arrhythmia,ribeiro2020ecg,attia2019lvsd}. The latent representations of these models, however, generally lack a physical interpretation. Such models reproduce the statistics of the training data without explicitly representing the physiological mechanisms that generate them, making it difficult to validate their latent variables against physiological measurements or to simulate interventions absent from the training data \cite{rudin2019blackbox}. Physics-informed machine learning combines data with known physical laws \cite{karniadakis2021piml,raissi2019pinn}, including for cardiac activation \cite{sahlicostabal2020pinn}, although it has mostly been used to reconstruct individual systems rather than to model populations. The challenge is therefore to combine the ability of generative models to learn population variability from large clinical databases with the physiological interpretability and simulation capabilities of mechanistic models.

Here we present PurCA, a physics-based generative model for cardiac digital twins. Rather than directly generating ECGs from an abstract latent space, PurCA generates the parameters of a near-real-time physical model of the ventricles, the torso and the cardiac conduction system, including the Purkinje network. Digital twins that follow the known physics of cardiac electrophysiology can be quickly constructed from these parameters. A neural surrogate trained on more than three million simulated ECGs is embedded within the decoder of a variational autoencoder. The autoencoder is trained on more than half a million recorded ECGs from MIMIC-IV \cite{johnson2023mimiciv}, together with information on sex, body size, ECG diagnosis and, when available, echocardiographic measurements, thereby learning a joint distribution of anatomical and electrophysiological parameters. The same model can be conditioned on progressively richer data, from routine ECGs to echocardiography, chest X-rays and imaged anatomy. The generated twins reproduce the distribution of clinical ECG measurements in held-out patients. In patients receiving cardiac resynchronisation therapy, left ventricular activation inferred from the ECG without patient-specific anatomical information shows comparable agreement with invasive electroanatomical maps to that obtained with twins built from the patient's own imaged anatomy. PurCA also reproduces paced ECGs using the physiological properties inferred before pacemaker implantation. In 125,475 patients, the inferred physical parameters are associated with cardiac and non-cardiac disease and are already altered years before diagnosis. PurCA provides a population-informed physiological foundation for cardiac digital twins, enabling mechanistic studies at unprecedented scale.

\section{Results}\label{sec:results}
\subsection{A physics-based generative model of the ventricles and the ECG}

The objective of a generative model of cardiac digital twins is twofold: to produce virtual subjects whose anatomy and electrophysiology resemble those of real patients, and to identify the digital twins of individual patients from a variety of measurements. Generative models of ECGs and cardiac anatomy learn to produce such subjects directly from data. However, they describe each subject by abstract latent variables without a direct physiological interpretation \cite{thambawita2021deepfake,beetz2022vmae}. Our key contribution is to embed a physical simulator within the decoder of the generative model. Each point in the latent space is mapped to a set of physical parameters of the ventricles, the conduction system and the torso, which can be constrained directly or indirectly by clinical measurements.

\begin{figure}[!tbp]
\centering
\includegraphics[width=\textwidth]{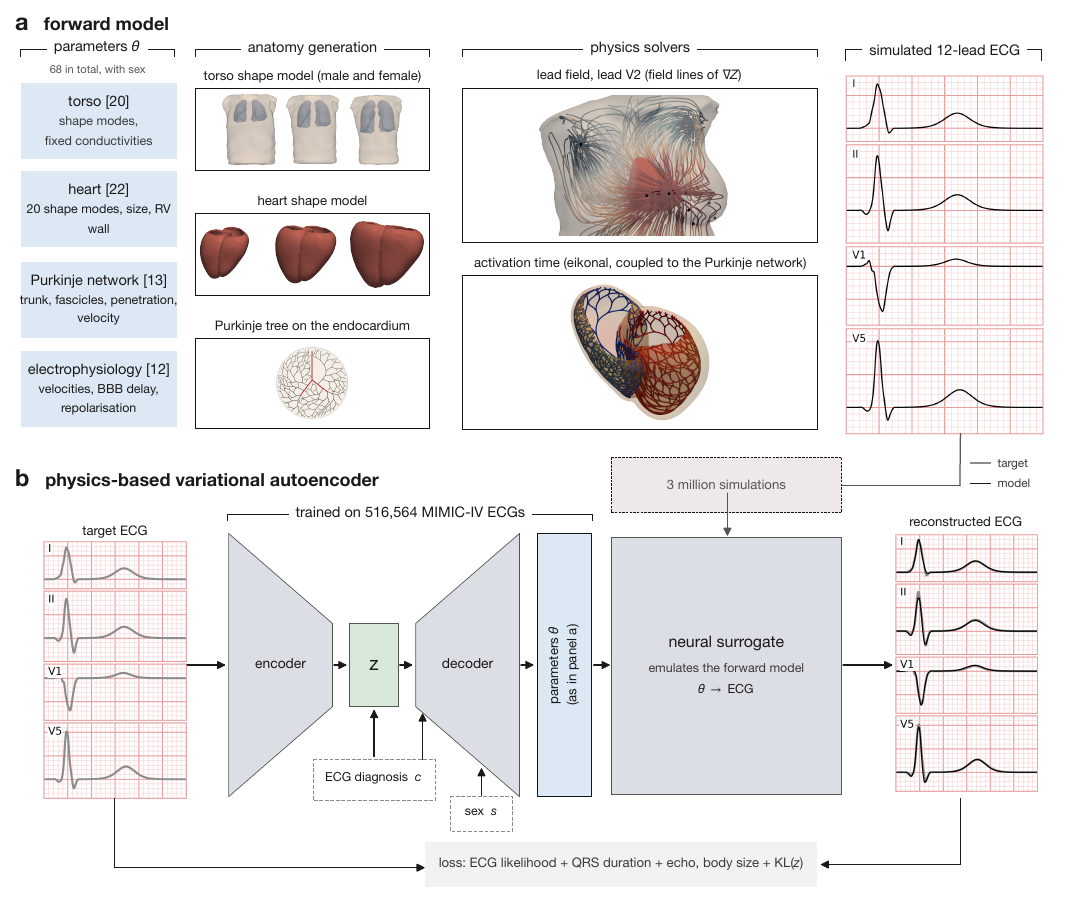}
\caption{Overview of PurCA.
\textbf{(a)} Forward model of ventricular electrophysiology.
The 68 model inputs describe the torso, heart, Purkinje networks
and electrophysiological properties, including sex.
Ventricular activation is computed using an eikonal model coupled
to the Purkinje network, and the 12-lead ECG using the lead-field
method (field lines of $\nabla Z$ for lead V2 are shown).
\textbf{(b)} Physics-based variational autoencoder.
The encoder maps the ECG to a latent representation $z$,
which the decoder maps to physical parameters $\theta$.
A neural surrogate trained on three million simulations
emulates the forward model and reconstructs the ECG.
The autoencoder is trained on 516,564 MIMIC-IV ECGs,
incorporating ECG diagnosis, sex, body size and, when available,
echocardiographic measurements.
The anatomical models and ECGs shown are synthetic.
ECG grid spacing is 20 ms $\times$ 0.1 mV.}
\label{fig:overview}
\end{figure}

In particular, PurCA represents each virtual subject by the parameters of a physical model, which comprise the shape and size of the ventricles and torso, the left and right Purkinje networks, the myocardial and Purkinje conduction velocities, the interventricular delay and the repolarisation profile (Fig.~\ref{fig:overview}a; Methods). The Purkinje networks are grown by fractal bifurcation on the left and right endocardium \cite{sahlicostabal2016purkinje,alvarezbarrientos2025purkinje} and are coupled to the myocardium. The ventricular activation times are computed using an anisotropic eikonal equation. Repolarisation times are calculated from the activation times and a spatially varying action potential duration. The 12-lead ECG is computed using a template for the transmembrane potential and the lead fields of the ECG electrodes, computed once for each anatomical configuration. We trained a neural surrogate on three million simulations of this model, which maps the parameters to the 12-lead ECG. The surrogate is embedded within the decoder of a variational autoencoder trained on MIMIC-IV ECGs (516,564 training and 174,421 test recordings, split by patient). The model is trained with information on ECG diagnosis, sex, height, weight and, when available, echocardiographic LV measurements (Fig.~\ref{fig:overview}b). Because the decoder is a physical model, every generated subject can be simulated using the full physics.

\begin{figure}[!tbp]
\centering
\includegraphics[width=\textwidth]{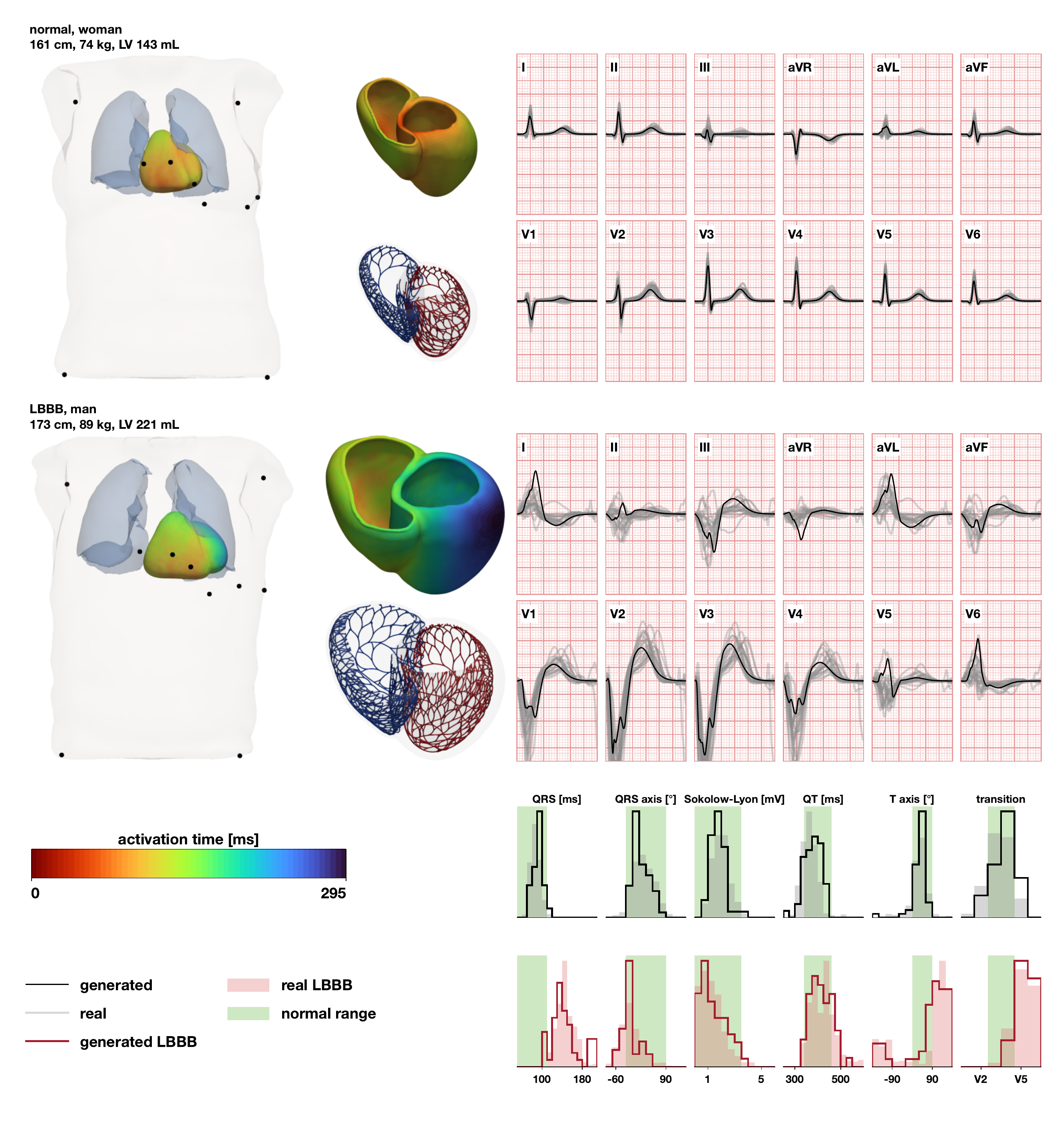}
\caption{Virtual subjects generated by PurCA and simulated in full. A woman with normal ECG (top) and a man with LBBB (middle) were generated using the clinical measurements of representative held-out MIMIC-IV patients.
Left: torso, lungs and ECG electrodes.
Centre: ventricular activation maps and left (red) and right (blue) Purkinje networks.
Right: generated 12-lead ECG (black) overlaid on the 20 closest held-out ECGs (grey), irrespective of diagnosis and sex. ECG grid spacing is 20 ms $\times$ 0.1 mV.
Bottom: distributions of ECG metrics for held-out patients (filled histograms, 435 normal and 155 LBBB) and generated subjects (outlines, 50 per condition), weighted to equal proportions of women and men. Green shading indicates reference ranges for healthy adults~\cite{rijnbeek2014normal}.}
\label{fig:generation}
\end{figure}

Fig.~\ref{fig:generation} shows a woman with a normal ECG and a man with LBBB, generated from the measurements of held-out patients, together with their torso, activation map, Purkinje networks and 12-lead ECG. Searched over all 174,421 held-out recordings by waveform and QRS duration, the real ECGs closest to each generated one have the same condition. Of the 20 closest to the generated woman (median NRMSE 0.36), 13 are normal and none show a block, and of the 20 closest to the generated man (median NRMSE 0.60), 12 are LBBB and none are normal. Over 50 simulated subjects per condition, the clinical measurements follow the distribution of held-out patients (435 normal and 155 LBBB). In both conditions, the interquartile ranges of the QRS duration, QRS axis, QT interval and T axis of the generated subjects overlap with those of the held-out patients, and in LBBB the R-wave transition occurs at V5--V6 in both groups (Fig.~\ref{fig:generation}).

\subsection{Conditional generation of digital twins}

Conditioning PurCA on the measurements of a patient yields a posterior distribution over the parameters of the digital twin given the data, which should concentrate near the true values when the measurements are informative and remain broad when they leave parameters undetermined. Since the true parameters of real patients are unknown, we first conditioned the model on synthetic patients with known parameters and quantified how the posterior narrows as measurements are added to the ECG.

We drew 150 synthetic patients from the model, simulated them in full with real beat-to-beat noise and fitted them with increasing amounts of data (Supplementary Fig.~S1). From the ECG, sex and condition (automatically derived from the ECG), the median activation-time error was 7.4 ms in the 30 of these patients whose fits were re-simulated in full (Supplementary Fig.~S1c), and the 90\% posterior intervals covered the truth in 75--95\% of cases, depending on the parameter group. Height, weight and echocardiography changed the error little (6.4--6.6 ms), whereas the exact heart and torso shape reduced it to 2.8 ms, against a floor of 1.9--2.3 ms from remeshing. In these synthetic patients, the ECG thus constrains the activation pattern of the digital twin to within a few milliseconds without imaging, which we tested in patients against invasive maps in the next section.

Regarding the posterior distribution of model parameters conditioned on different measurements, the ECG with sex and the ECG-derived condition narrowed this distribution to approximately half of the population spread for every parameter group (posterior-to-prior standard deviation 0.46--0.57). The posterior mean of the conduction parameters lay within 0.38 prior standard deviations of the truth, and for the interventricular delay within 4.4 ms. The ECG also carried information regarding the body: height was recovered with a mean absolute error of 2 cm and weight of 4.4 kg, although these measurements were not provided. The 90\% posterior credible intervals covered the true parameters in 95\% of patients for the T wave and 84--89\% for the conduction parameters and the delay, whereas for the anatomy they covered it in 75--76\%, indicating a somewhat overconfident posterior distribution. Height, weight and echocardiography narrowed the posterior only slightly (posterior-to-prior standard deviation 0.42--0.55 across parameter groups). The exact heart shape, in contrast, reduced the error of the anatomy by a factor of eight or more and that of the conduction parameters and the delay by a factor of four to five, raised the fraction of patients whose true parameters fell within the 90\% posterior intervals to 93--100\%, and brought the LV--RV delay error to within 0.9 ms.

\subsection{Validation against electroanatomical maps}

\begin{figure}[!tbp]
\centering
\includegraphics[width=\textwidth,height=0.83\textheight,keepaspectratio]{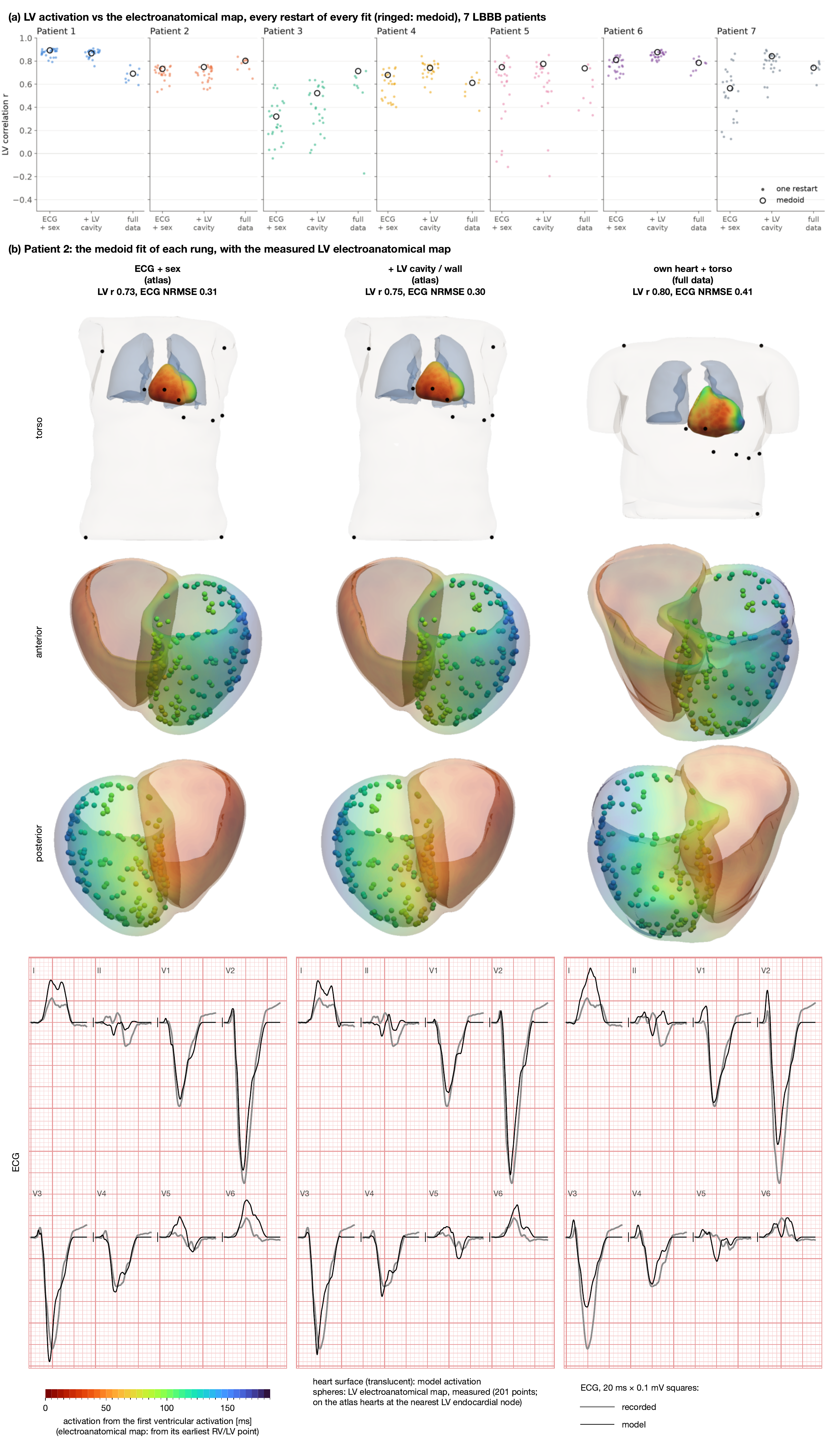}
\caption{Validation of inferred LV activation against invasive
electroanatomical maps in seven patients with LBBB undergoing CRT.
Models were fitted using three levels of patient data: ECG and sex,
additional LV dimensions measured on the segmented heart to emulate echocardiography,
and patient-specific heart and torso anatomy from imaging.
\textbf{(a)} Pearson correlation between simulated and measured LV
endocardial activation times for each optimisation restart (dots)
and the medoid fit (ring).
\textbf{(b)} Medoid fits for patient 2 at each level of data availability,
showing the torso and heart, anterior and posterior views of the
ventricular activation maps with invasive measurements (spheres),
and recorded (grey) and simulated (black) ECGs.
Activation times are displayed on a common colour scale.
ECG grid spacing is 20 ms $\times$ 0.1 mV.}
\label{fig:crt}
\end{figure}

Recovering ventricular activation times from the ECG is a severely ill-posed inverse problem, since distinct combinations of cardiac anatomy and activation sequences can generate nearly identical body-surface potentials. Invasive electroanatomical maps provide an independent means of validating the predicted activation times, which can be compared with the local activation times annotated from the recorded electrograms. We compared the inferred LV activation with electroanatomical maps acquired before CRT implantation in seven patients, which sample the endocardial activation time at several hundred locations (Fig.~\ref{fig:crt}). Each patient was fitted with full simulations at three levels of data: the ECG and sex on three atlas hearts generated by the generative model, adding the LV end-diastolic diameter and septal and posterior wall thicknesses measured on the patient's segmented heart, emulating an echocardiogram, and the patient's heart, torso and lead fields from MRI. The modelled and measured LV activation times showed good agreement, with correlations of 0.68, 0.77 and 0.73 on average over the different levels of data, and the differences between the three levels were smaller than the spread between restarts of the same patient and not significant (Wilcoxon signed-rank tests, Holm-corrected p $\ge$ 0.14). The ECG, sex and LV dimensions emulating echocardiography therefore yielded agreement with the measured LV activation sequence comparable to that obtained with the patient's imaged anatomy in this cohort. The patient's own torso did not improve the ECG fit either (per-heart normalised error 0.32--0.67, against 0.28--0.41 on the atlas hearts).

\subsection{Tracking the development of bundle branch block}

Next, we test the ability of PurCA digital twins to track changes over time in patients with multiple ECG recordings in the MIMIC-IV database. The onset of bundle branch block constitutes a natural experiment from the longitudinal ECG archives. In this condition, conduction along the left or right bundle branch is blocked or severely delayed, and the affected ventricle is activated late by slow myocardial conduction from the opposite ventricle, widening the QRS complex to 120 ms or more. Thus, the conduction system changes abruptly while the anatomy remains largely unchanged.

\begin{figure}[!tbp]
\centering
\includegraphics[width=\textwidth]{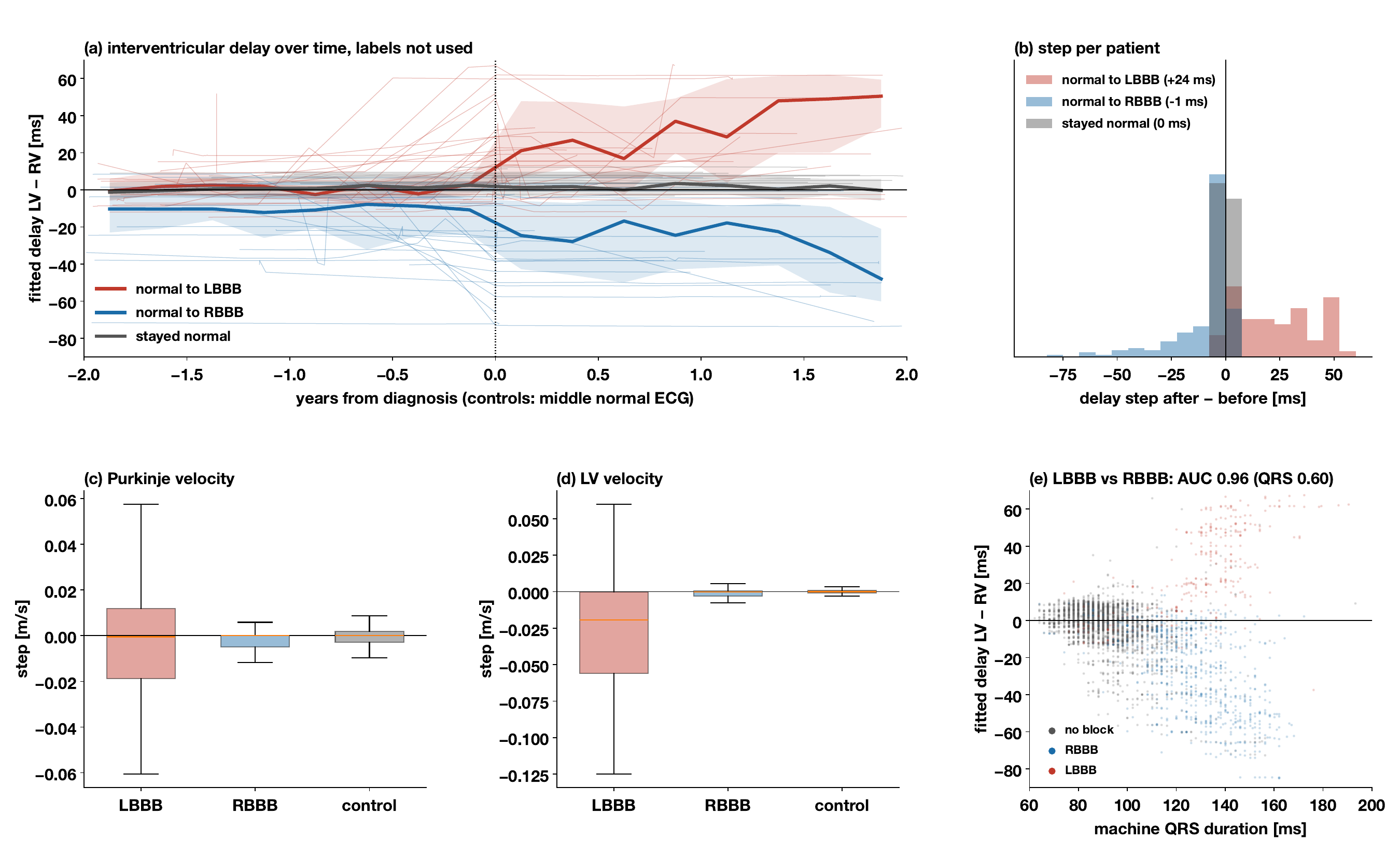}
\caption{Tracking the development of bundle branch block without
diagnostic labels. Joint inference from 4,219 ECGs of 432 MIMIC-IV
patients: 64 developing LBBB, 152 developing RBBB and 216 controls.
Anatomical parameters are strongly regularised towards common
patient-specific values, while electrophysiological parameters are
allowed to vary.
\textbf{(a)} Inferred LV--RV activation delay relative to the time of
diagnosis (middle ECG for controls). Thin lines represent individual
patients, thick lines the medians in three-month bins, and shaded
areas the interquartile ranges.
\textbf{(b)} Within-patient changes in mean activation delay before
and after diagnosis.
\textbf{(c,d)} Corresponding changes in Purkinje and LV myocardial
conduction velocities.
\textbf{(e)} Inferred activation delay against machine-measured
QRS duration for all ECGs, coloured by diagnosis.}
\label{fig:joint}
\end{figure}

We jointly fitted the 4,219 ECGs recorded within two years of the diagnosis (at most 16 per patient) of 432 MIMIC-IV patients without informing the model which ECGs show a block. The cohort comprised 64 patients whose ECG changed from normal to a persistent LBBB, 152 whose ECG changed to RBBB, and 216 who remained normal (Fig.~\ref{fig:joint}). The fitted bundle branch activation delay stepped by a median of +24 ms (IQR 7 to 41 ms) at the onset of LBBB, while the median change in controls stayed around 0 ms. In patients who developed RBBB, the fitted delay was negative after the diagnosis, as expected, although it was frequently already negative on the ECGs recorded before the diagnosis. The median step at the onset of RBBB was therefore only -1 ms (IQR -13 to 0), and 27\% of these patients stepped below -10 ms. The ECGs preceding an RBBB were not uniformly normal and included ECGs with a machine statement of incomplete RBBB (21 of the 152 patients, median delay -21 ms) or intermittent RBBB (19 patients). Even the ECGs of the future RBBB group that the machine classified as normal showed a negative delay (-7 ms, against +3 ms in the controls) and a wider QRS complex (96 against 86 ms), and the delay became more negative as the QRS widened (Spearman $\rho$ = -0.37 over all pre-diagnosis ECGs). The model thus sees the right-sided conduction slowing that precedes the RBBB label, which is consistent with the gradual progression of right bundle branch disease. Per ECG, the fitted delay (positive when the LV is activated late) distinguished left from right block with an AUC of 0.96, where the QRS duration gave 0.60, and the size of the step followed the change in QRS duration (r = 0.71). At the onset of LBBB, the fitted LV myocardial velocity decreased by a median of about 0.02 m/s and the Purkinje velocity was unchanged on average, although its step varied widely between patients. Neither velocity changed at a new RBBB or in the controls (Fig.~\ref{fig:joint}c,d).

\subsection{External validation on PTB-XL}

To assess the generalisability of PurCA to an independent clinical dataset, we used PTB-XL~\cite{wagner2020ptbxl}, which was not used to train the surrogate or the autoencoder. We fitted one ECG of each of 7,068 patients with the same setting as in MIMIC-IV, given the ECG, sex and the machine QRS duration \cite{strodthoff2023ptbxlplus} but not the diagnosis, and compared the obtained posterior distributions with the cardiologists' labels. The fitted interventricular delay was +66 ms (IQR 58 to 73 ms) in complete LBBB, -61 ms (-67 to -52 ms) in complete RBBB, -7 ms in incomplete RBBB and 0 ms in normal ECGs (Supplementary Fig.~S3a). The fitted delay distinguished left from right block with an AUC of 0.996 (95\% CI 0.990--1.000), against 0.96 in MIMIC-IV (Supplementary Fig.~S3b). In left anterior fascicular block (1,213 ECGs) the inferred LV conduction system differed: the common LV trunk before the fascicles divide was twice as long as in subjects with normal ECGs (median 26 against 13 mm, AUC 0.90), and the second fascicle longer (AUC 0.83). Left posterior fascicular block (70 ECGs) also showed a longer trunk (AUC 0.83), although the two blocks were not separated well (AUC 0.71 at best). In LVH, judged by the cardiologists largely from QRS voltage, the fitted LV wall was thicker (AUC 0.75, and 0.80 after adjustment for the model's own body size, Supplementary Fig.~S3d) and the LV cavity larger (0.71), whereas the RV wall was not (0.46).

\subsection{Simulating CRT response in the digital twin}

The core premise of cardiac digital twins is that they can be used to predict the response to interventions. We tested the ability of PurCA to simulate cardiac resynchronisation therapy (CRT) by first constructing digital twins based on pre-implantation ECGs and then virtually implanting a pacemaker, which alters the ventricular activation in a known manner. With fixed parameters, except for the lead position and timing, which are unknown, we compared against the paced ECG recorded after the implant.

\begin{figure}[!tbp]
\centering
\includegraphics[width=\textwidth]{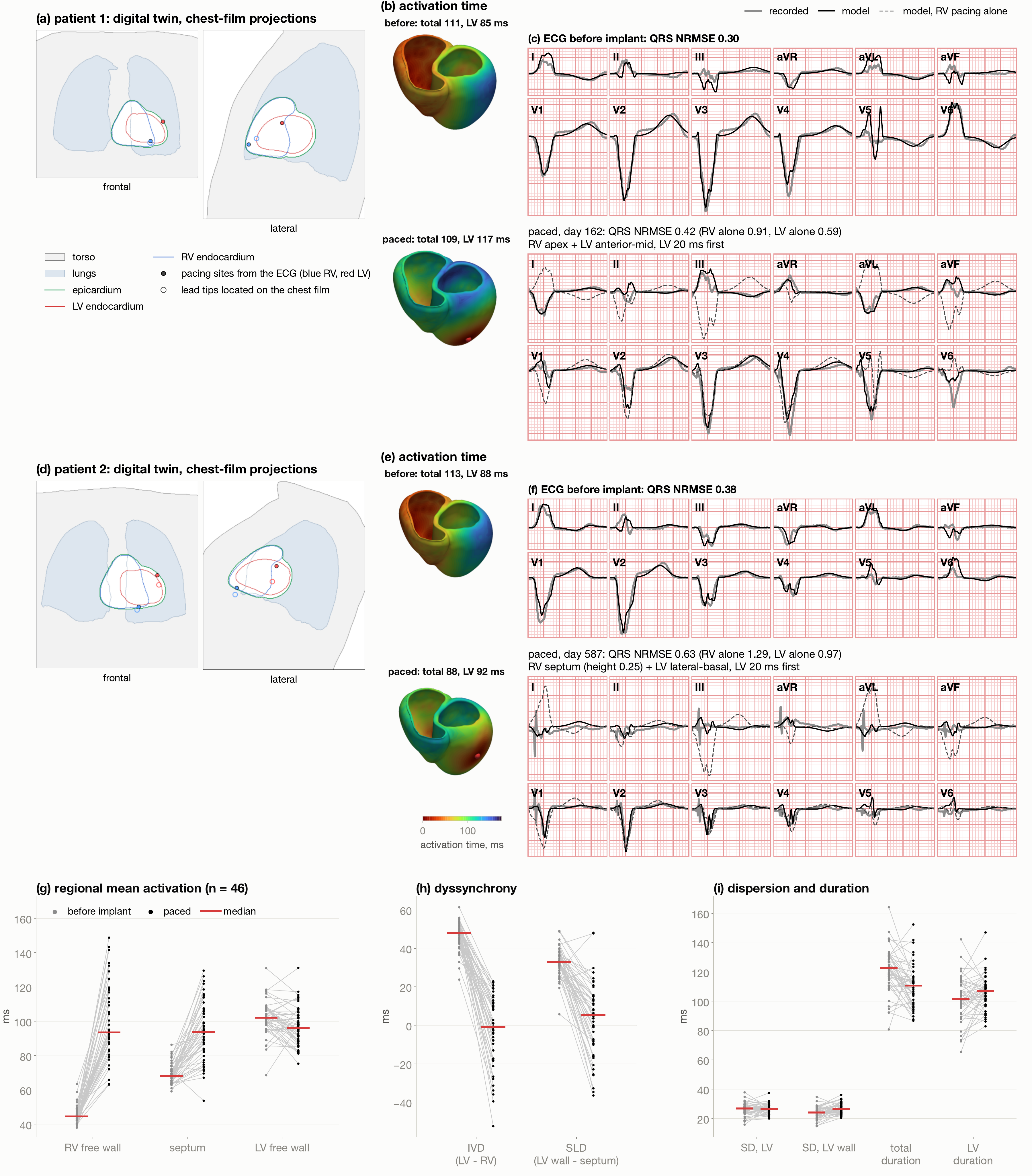}
\caption{Simulation of cardiac resynchronisation therapy in 46 MIMIC-IV patients with LBBB. Digital twins were fitted to the pre-implant ECG, and pacing sites and V--V offset were inferred from the paced ECG without recalibrating the physiological parameters. \textbf{(a,d)} Schematic of the fitted torso, lungs and heart in the frontal and lateral projections of the patient's chest radiographs, with the inferred pacing sites and the lead tips located on the radiographs. The radiographs are not shown and were not used in the fit. \textbf{(b,e)} Activation maps before implantation and during biventricular pacing, with inferred RV (blue) and LV (red) pacing sites. \textbf{(c,f)} Recorded (grey) and simulated (black) ECGs, with RV pacing alone shown dashed. ECG grid spacing is 20 ms $\times$ 0.1 mV. \textbf{(g--i)} Electrical dyssynchrony before implantation (grey) and during pacing (black) across all 46 patients, with lines connecting individual patients and red bars indicating medians \cite{bergantin2026crt}. \textbf{(g)} Regional mean activation times. \textbf{(h)} Interventricular (IVD) and septal-to-lateral (SLD) delays. \textbf{(i)} LV activation time dispersion and ventricular activation durations (2nd to 98th percentile).}
\label{fig:pacing}
\end{figure}

Of the MIMIC-IV patients with a CRT implant, 52 had a complete LBBB before the implant and a paced ECG in the year after (Methods). We fitted the pre-implant ECG of each with full forward simulations. The pacing sites and the interventricular pacing offset (V--V offset) were then located on each paced ECG without recalibrating the underlying electrophysiological properties (Fig.~\ref{fig:pacing}). Model construction failed in one patient, whose Purkinje network could not be grown on the fitted heart. In five, every group of similar paced ECGs resembled the patient's own LBBB beat (median correlation above 0.8), which suggests fusion or loss of capture. We report the results for the remaining 46. The pre-implant fits had a median QRS error of 0.39 (IQR 0.34--0.48). With biventricular pacing the error was 0.56 (0.52--0.67), and 0.65 with the leads paced simultaneously, against 1.08 for RV and 0.87 for LV pacing alone. Biventricular pacing therefore fitted better than RV pacing alone in all 46 patients and better than LV pacing alone in 45 (Supplementary Fig.~S2a). The model reproduced the reduction in QRS amplitude. The simulated paced QRS duration agreed with the recorded one to within 15 ms in 32 of the 45 patients with a measurable paced QRS, with a median difference of -6 ms (IQR -19 to +3 ms), the same small bias as in the pre-implant fits. In the model, pacing removed the interventricular delay, from a median of 48 to -1 ms, and most of the septal-to-lateral delay, from 33 to 5 ms. The resynchronisation resulted from a later activation of the RV free wall and the septum (45 to 94 and 68 to 94 ms) and a slightly earlier activation of the LV free wall (102 to 96 ms), whereas the dispersion of activation within the LV remained unchanged (standard deviation 27 ms, Fig.~\ref{fig:pacing}g--i). In seven patients with chest X rays, conditioning the position and orientation of the heart on the films moved the heart by up to 11 mm without improving the paced fits (median 0.67 to 0.65). Thus, the results are computed without the radiographic information.

\subsection{Mechanistic phenotyping of cardiac and non-cardiac disease}

\begin{figure}[!tbp]
\centering
\includegraphics[width=\textwidth,trim=50 20 50 20,clip]{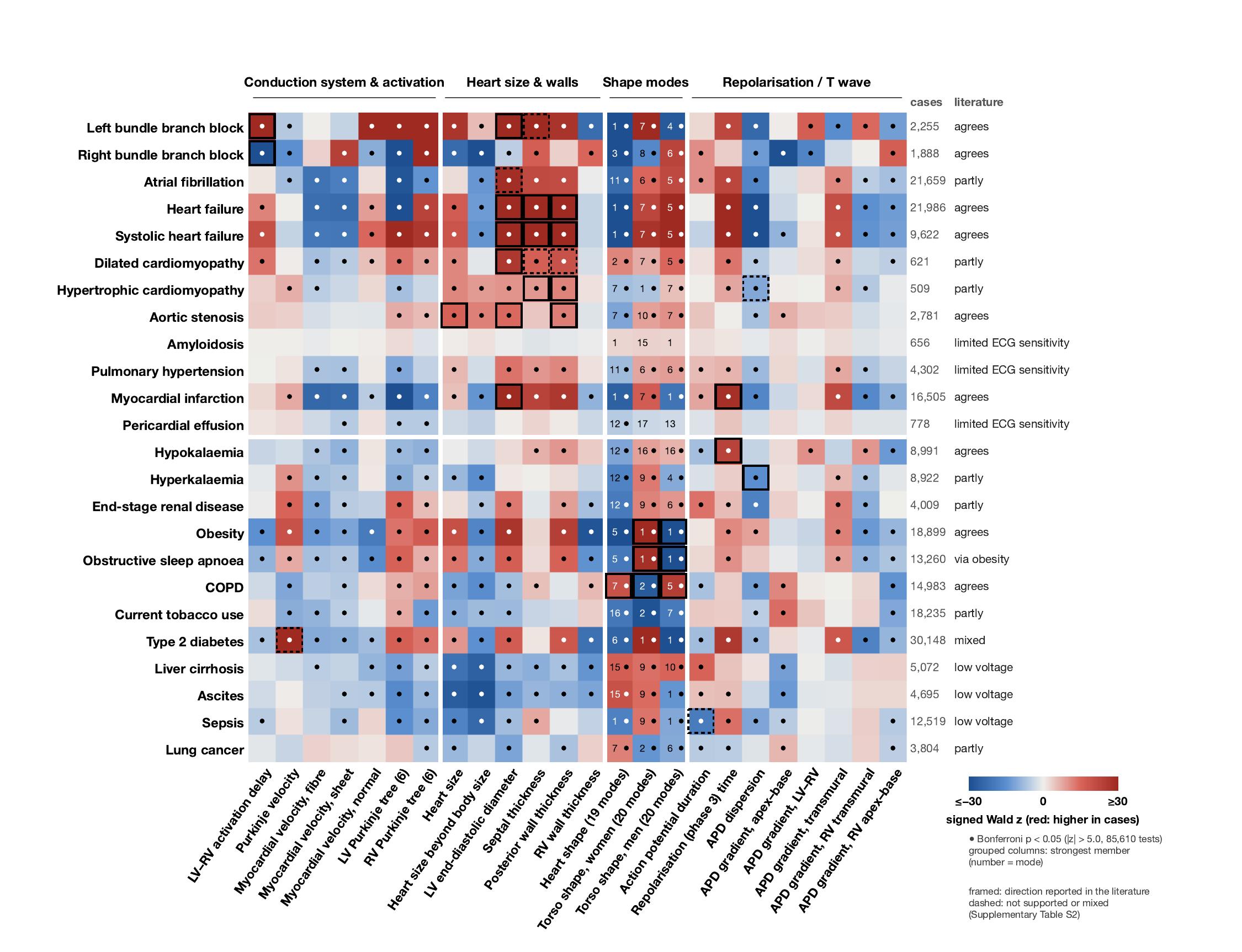}
\caption{Phenome-wide associations of the inferred model parameters with cardiac and non-cardiac diseases (125,475 MIMIC-IV patients, earliest ECG per patient). Colours indicate signed Wald $z$ statistics from logistic regression adjusted for age and sex (red: higher parameter values in cases). Controls exclude patients with diagnoses in the same phecode family. Grouped columns show the parameter with the largest $|z|$ (numbers indicate shape mode indices). Torso shape modes are analysed separately for women and men. Dots indicate significant associations after Bonferroni correction ($p<0.05$, 85,610 tests). Solid and dashed frames indicate associations supported by the literature and those with limited or conflicting evidence, respectively. The rightmost columns report case numbers and overall agreement with the literature (Supplementary Table~S2).}
\label{fig:phewas}
\end{figure}

PurCA enables rapid calibration of a digital twin from the ECG with the variational autoencoder, yielding physically interpretable parameters. We fitted 125,475 MIMIC-IV patients and considered the resulting PurCA parameters as a mechanistic phenome, a physiological representation of the population. We investigated their associations with clinical diagnoses and compared them with those reported in the literature for different conditions (Supplementary Table S2). Specifically, we performed a phenome-wide association study (PheWAS) \cite{denny2010phewas,denny2013phewas} of the parameters of each patient's earliest ECG, which recovered the expected cardiac patterns (Fig.~\ref{fig:phewas}, signed Wald z statistics adjusted for age and sex). LBBB was associated with a later LV than RV activation (z = +65), as observed in invasive maps of LBBB \cite{vassallo1984lbbb,auricchio2004lbbb}, and a larger LV \cite{schneider1979lbbb,vernooy2005lbbb}. RBBB came with a later RV activation (z = -59) and a changed RV Purkinje network. Heart failure, systolic heart failure and dilated cardiomyopathy were associated with a larger LV diameter (z up to +57) and thicker walls, consistent with ventricular remodelling in patients with a reduced ejection fraction \cite{Nauta2020}. In aortic stenosis, the inferred heart was larger and the posterior wall thicker, consistent with a pressure-overload hypertrophy that ECG voltage criteria can detect \cite{Buchner2009}. Myocardial infarction came with a larger LV and a longer repolarisation, as after infarction \cite{bolognese2002remodel,schwartz1978qtmi}. The thicker septum in LBBB has less support in the literature, since hypertensive patients with LBBB have no greater LV mass than those without \cite{li2004lbbblife}, and may instead compensate for slow transseptal activation.

Where the ECG is known to have limited sensitivity, the model generally found weaker associations. No parameter was significant in amyloidosis, in which ventricular wall thickening may be accompanied by reduced ECG voltage \cite{Carroll1982}. Pulmonary hypertension showed a signature in LV and not in RV parameters, as expected from a condition that in hospital cohorts is mostly due to left heart disease \cite{Wijeratne2018} and whose RV hypertrophy the ECG rarely detects \cite{Whitman2014}. Pericardial effusion also gave weak signals \cite{Eisenberg1996}.

Non-cardiac conditions also left a signature in the inferred PurCA phenome. The torso modes differ between the sexes and were tested in women and men separately. Obesity, sleep apnoea and type 2 diabetes appeared in the first torso mode, which follows the body mass index in both sexes ($|z| = 50$ in women and 53 in men for obesity), consistent with an obese chest turning the heart and the electrical axis to the left \cite{Sathananthan2015,Alpert2001}. Chronic obstructive pulmonary disease moved the first torso mode the opposite way and had its strongest signal in other torso modes (mode 2 in women, z = -27, and mode 5 in men, z = +25), with a more vertical heart \cite{Thomas2011}. Repolarisation was longer in hypokalaemia and more uniform in hyperkalaemia, as their effects on the action potential predict \cite{weiss2017hypohyperkalemia,kildegaard2024hypokalemia}. The inferred Purkinje conduction velocity was faster in type 2 diabetes (z = +32) and end-stage renal disease (+15). The association with diabetes was unchanged by adjustment for heart rate (+31) and became stronger when the QRS duration was included (z = +37), indicating that the association is not simply explained by differences in QRS duration. A slightly narrower QRS has been reported in type 2 diabetes \cite{bertrand2024t2dm}, whereas slower conduction has been reported in diabetic rats \cite{olsen2013zdf}.

Some associations may reflect physiological effects that the model cannot represent. The low ECG voltage of cirrhosis, ascites and sepsis, which comes from fluid and oedema around the heart \cite{Madias2001,CichozLach2015,Na2024}, is associated with a smaller inferred heart, although hearts in cirrhosis are larger \cite{Pozzi1997}.

\subsection{Physiological signatures preceding clinical diagnosis}

Next, we test whether the parameters are already altered before a disease is first diagnosed, in a later admission up to 10 years after the ECG. We use ridge-penalised Cox proportional hazards models \cite{cox1972} of the time to a first diagnosis, evaluated by Harrell's C \cite{harrell1982}, which measures the proportion of comparable patient pairs for which the model correctly ranks the time to the event. We compared against a baseline comprising age, sex and the machine ECG measurements. The gain in C is computed with all 70 parameters, and for each of the 12 prespecified endpoints we report the three parameters chosen most often by a forward selection inside the training folds (Methods).

The results are shown in Figure 7. Among patients without a previous diagnosis of the disease at the time of the ECG, and after adjustment for age, sex and the machine ECG measurements, a larger LV diameter preceded LBBB (hazard ratio 1.53 per standard deviation), cardiomyopathy (1.41), ventricular tachycardia (1.36) and heart failure (1.21), while later RV activation relative to the LV preceded a new diagnosis of RBBB (0.58 per standard deviation of the LV--RV delay). Both associations hold after adjustment for the machine measurements, and the parameters therefore add information that these measurements do not contain. Adding the parameters to the baseline raised C in 10 of the 12 prespecified endpoints, most for cardiomyopathy (0.734 to 0.781), LBBB (0.789 to 0.835), ventricular tachycardia (0.727 to 0.762) and heart failure (0.747 to 0.775). The gains persisted when the first year of follow-up was excluded, indicating that the inferred parameters carry information well before diagnosis, and in patients not used to train the autoencoder. The gains also matched those of a physics-free summary of the beat (principal components of the median beat, with C values within 0.003 for 11 of the 12 endpoints and 0.811 against 0.819 for RBBB). The physical parametrisation thus retains nearly all the prognostic information captured by the principal components for these endpoints. A small number of parameters accounts for most of the signal. Three parameters reach C = 0.80 for a new LBBB, and the LV--RV delay alone reaches 0.783 for a new RBBB, against 0.789 for all machine measurements.

\begin{figure}[!tbp]
\centering
\includegraphics[width=\textwidth]{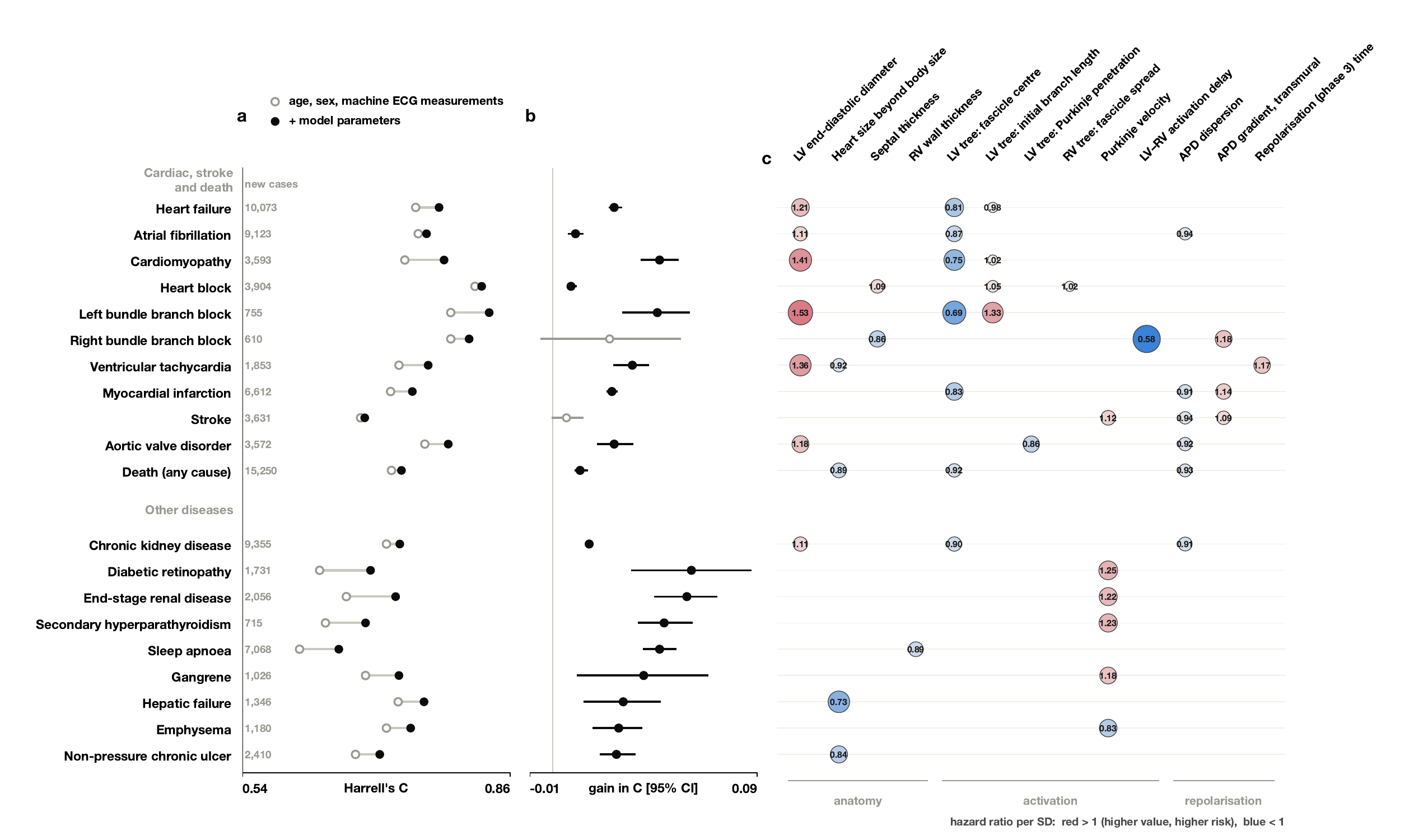}
\caption{Associations of inferred model parameters with subsequent clinical diagnoses and death (125,475 MIMIC-IV patients, earliest ECG per patient). Patients with a previous diagnosis of the disease are excluded; new cases (grey numbers) are first diagnoses recorded more than 30 days after the ECG, with up to 10 years of follow-up. \textbf{(a)} Five-fold cross-validated Harrell's $C$ for Cox models using age, sex and machine ECG measurements (open circles), with the addition of the 70 model parameters (filled circles). \textbf{(b)} Gain in $C$ with 95\% confidence intervals (filled circles when the interval excludes zero). \textbf{(c)} Hazard ratios per standard deviation of selected model parameters, adjusted for age, sex and machine ECG measurements (red: HR $>1$; blue: HR $<1$; circle area proportional to $|\log\mathrm{HR}|$). Three parameters selected by forward selection within the training folds are shown for each of the 12 prespecified endpoints, and the parameter with the largest score statistic for each additional disease. The latter were selected from 983 diseases according to the gain in $C$, one per organ system (Methods).}
\label{fig:incident}
\end{figure}

The key parameters overlapped between related diseases. A larger LV diameter preceded LBBB, cardiomyopathy, ventricular tachycardia and heart failure alike (Fig.~\ref{fig:incident}c), in line with the frequent co-occurrence of these diagnoses, since 83\% of the patients with a new cardiomyopathy were also coded with heart failure. RBBB was the exception among the conduction diseases, with a change in risk opposite to that of LBBB (r = $-$0.48). The discrimination of these models is modest, with 32 to 61\% of the new cases detected at 90\% specificity for a diagnosis within 5 years. Thus, these results can be seen as physiological changes that precede a diagnosis, instead of a predictive model.

Across 983 diseases, the parameters added information beyond the machine ECG measurements for 432 (likelihood-ratio test) and improved the cross-validated C for 222 (95\% confidence interval of the gain excluding zero). The largest gains outside the heart were for diabetic retinopathy (C 0.632 to 0.693), end-stage renal disease (0.664 to 0.723), sleep apnoea (0.608 to 0.655) and diabetes (0.600 to 0.645), and for hepatic failure (0.726 to 0.757). Hepatic failure was preceded by a heart smaller than expected from body size, which is consistent with the low-voltage finding identified in the phenome-wide association. A faster Purkinje velocity on the earliest ECG preceded diabetic retinopathy, end-stage renal disease and glomerular disease (hazard ratio 1.21--1.25 per standard deviation, and 1.15--1.21 in the 62,770 patients with electrolyte measurements). The velocity was weakly correlated with potassium, calcium, creatinine, glucose and HbA1c (Spearman |r| $\le$ 0.11). After adjustment for these variables, the association persisted for diabetes and diabetic retinopathy (hazard ratios 1.11 and 1.16 per standard deviation) and was reduced by approximately half for the renal diagnoses, consistent with kidney function already impaired at the time of the ECG.

\section{Discussion}\label{sec:discussion}
We have presented PurCA, a generative model of cardiac digital twins in which the latent variables are mapped to interpretable physical parameters of the ventricles, the conduction system and the torso. Combining three million mechanistic simulations with more than half a million recorded ECGs, PurCA learns a population distribution of physical models whose simulated ECGs reproduce the variability observed in clinical data. The model converts the data available for a patient, from a routine ECG to an echocardiogram, chest radiographs or imaged anatomy, into a posterior distribution over electrophysiological digital twins. Tested on clinical data, we obtained four main findings. First, digital twins built from the ECG, sex and LV dimensions emulating echocardiography yielded agreement with the measured LV activation sequence of patients with LBBB comparable to that of twins built from the patient's imaged heart and torso, when both were tested against invasive electroanatomical maps. Second, the digital twins followed changes in the conduction system over time, recovering the development of bundle branch block without the diagnosis being provided to the model. Third, digital twins built from the pre-implantation ECG reproduced the ECG after cardiac resynchronisation therapy without recalibrating the underlying anatomy and electrophysiology. Fourth, the inferred physical parameters were associated with cardiac and non-cardiac disease and carried information about diseases diagnosed years after the ECG, with a prognostic discrimination comparable to that of a physics-free representation of the ECG. These findings illustrate the versatility and the potential of a mechanistic representation learned from routine clinical data.

\paragraph{Running three million simulations does not come for free}

The mechanistic embedding of PurCA relies on a large number of realistic simulations, 3 $\times$ 2$^{20}$ = 3,145,728 to be precise. This was made possible by a combination of computational power provided by HPC infrastructure, a validated reduced-order model of ventricular electrophysiology based on the eikonal equation and the lead-field method \cite{schrotter2026}, and a highly optimised GPU implementation \cite{pezzuto2017conductivities}, with an amortised cost of 0.58 node-seconds per simulation, or 2.3 GPU-seconds on nodes with four GPUs, including meshing and lead fields. Several fundamental modelling choices were also critical to obtaining physiologically realistic ECGs, from the algorithm for generating the Purkinje networks to the choice of tissue conductivities and conduction velocities. The importance of the cross-fibre conductivity, for instance, is often overlooked, despite its role in determining ECG amplitudes. It is also worth noting that a more classical reaction--diffusion approach would have been considerably more demanding numerically, owing to the anisotropy of cardiac tissue and the fine spatial resolution required to accurately resolve propagation in directions of low conductivity \cite{bishopplank2025, pezzuto2016}. The substantial computational effort invested in constructing this population is amortised over all subsequent applications of PurCA, without the need to repeat it for each new patient.

\paragraph{Learning a physiological prior}

A large number of curated simulations does not necessarily translate into an informative physiological prior or automatically improve the identifiability of the model parameters. It does, however, allow us to explore a large space of physical models capable of reproducing the variability of clinical ECGs. The joint distribution of parameters learned from the MIMIC-IV population and embedded into PurCA as a physiological prior assigns different probabilities to different regions of the parameter space so as to reproduce the statistics of the observed population. This may partly explain how PurCA can recover LV activation maps with reasonable accuracy from the ECG and a few generic patient characteristics, albeit in a small cohort of seven patients. While the identifiability problem is not resolved, the learned physiological prior provides a good way of determining which combinations of parameters are more plausible than others.
In fact, rather than constructing a population of digital twins by independently calibrating the model to each patient, we learn a distribution of physical models from which individual digital twins can subsequently be inferred.
Of course, reproducing the statistics of clinical ECGs does not guarantee that the learned distribution of physical parameters is itself physiologically correct: for that, new, informative and possibly invasive data can bridge the gap.

\paragraph{Data requirements for cardiac digital twins}

Cardiac digital twins have traditionally been built from high-resolution imaging, on the premise that the anatomy must be known before the electrophysiology can be inferred \cite{gillette2021framework,niederer2021scaling}. Imageless electrocardiographic imaging relaxes this premise in part, reconstructing the torso surface with a 3D camera and estimating the cardiac geometry from a statistical shape model fitted to the torso \cite{reventos2022imageless, molero2023imageless, reventos2026imageless}. PurCA goes one step further, as it does not require a torso scan and infers the torso, the heart and the conduction system from the ECG and routine clinical measurements. Our synthetic study (Supplementary Fig.~S1) and the electroanatomical maps quantify the effect of incorporating different sources of data, with anatomical information considerably improving the recovery of the individual model parameters. Interestingly, in the CRT patients, incorporating the imaged anatomy did not systematically improve the agreement with the measured LV activation maps. This, however, does not necessarily imply that the inferred anatomy is close to that of the patient; rather, that the quantity of interest (the activation map in LBBB patients) may be reasonably well constrained even when some of the physical parameters are not. The data requirements of a digital twin should therefore depend on its intended application, with imaging remaining essential where patient-specific anatomical details play a crucial role, such as the substrate-related (scar and fibrosis) arrhythmias~\cite{qadri2026accounting, boyle2019af}.

The physical model also provides a common representation of the different measurement modalities. While the ECG reflects the combined effects of many of the model parameters, other measurements can constrain more specific aspects of the model, for instance the ventricular dimensions from echocardiography or the position and orientation of the heart from chest radiographs. By design, incorporating an additional source of data in PurCA does not require retraining the generative model, provided that the measured quantity can be derived from the underlying physical model. An intriguing perspective is to use the uncertainty in a particular quantity of interest to determine which additional measurements would be most informative for a given patient, in the spirit of optimal experimental design.

\paragraph{Longitudinal digital twins}

The physical parametrisation of PurCA allows us to distinguish characteristics of a patient that remain approximately unchanged over time from those that evolve. In our longitudinal study, the anatomical parameters were strongly regularised towards common patient-specific values, whereas the electrophysiological parameters were allowed to vary. Multiple ECGs of the same patient may therefore provide complementary information about the underlying physical model, particularly when the mechanism of ventricular activation changes due to an emerging pathology. Without providing the ECG diagnosis, PurCA recovered the changes in ventricular activation associated with the development of bundle branch block. The evolution towards RBBB was particularly interesting, as a right-sided activation delay was already apparent in some ECGs classified as normal by the machine. A continuous description of conduction abnormalities in terms of physical parameters may thus complement their conventional categorical description. 
Although our analysis was retrospective, the same approach could be used to update a digital twin as new measurements become available, with different assumptions on the temporal variability of the parameters depending on the disease and the time interval between observations.
This perspective is particularly attractive given the relatively low cost of repeated ECG measurements and the increasing availability of ambulatory and wearable ECG devices, although the latter would require adapting the observation model to a more limited set of leads~\cite{lin2026bridging}, as well as the emerging role of AI in integrating such measurements with clinical data for personalised healthcare~\cite{heydari2026anatomy}.

\paragraph{From inference to prediction}

A key characteristic of digital twins is their ability to predict how their physical counterparts will respond to conditions it has not yet experienced \cite{glaessgen2012digitaltwin, nas2024digitaltwins}. We tested PurCA in this sense on cardiac resynchronisation therapy, where digital twins built from the ECG recorded before implantation reproduced the paced ECG without recalibrating the underlying anatomy and electrophysiology. Although the pacing sites and timing were inferred from the paced ECG, the same physical model was required to explain two substantially different ECG morphologies arising from different mechanisms of activation.
The same approach can be extended to other therapies whose effect on the heart can be represented in the forward model. The effects of drugs that modify the action potential, such as antiarrhythmic and QT-prolonging compounds, could be studied through changes in the repolarisation model~\cite{sahlicostabal2018drugs, sahlicostabal2019qt}, and catheter ablation through its effect on the conduction pathways, once scar is represented in the model \cite{prakosa2018vt, boyle2019af}. Because our digital twins can be built from a routine ECG, such predictions can be tested in large retrospective cohorts in which the therapy and the subsequent ECG are recorded.

\paragraph{Interpretable parameters at scale}

Deep networks trained on ECG archives predict structural disease and outcomes~\cite{attia2019lvsd, ribeiro2020ecg}, although their features are hard to interpret \cite{rudin2019blackbox}. The parameters of PurCA, on the other hand, have a physical meaning by construction.
Interestingly, the prognostic discrimination obtained with the PurCA parameters was comparable to that of a representation of similar dimensionality based on principal components of the ECG. Although this comparison is limited to the clinical endpoints investigated here, it suggests that much of the information relevant to these endpoints can be retained within a mechanistic representation. Unlike the principal components, however, the parameters of PurCA collectively define a physical model that can be used to perform numerical experiments, as we have shown for cardiac resynchronisation therapy.

Many of the cardiac associations identified in our phenome-wide analysis agree with what imaging, invasive mapping and population studies have shown for each disease. The model found few associations where the ECG is known to be insensitive, as in amyloidosis and pericardial effusion (Supplementary Table S2). Perhaps more interesting are the associations for which a physiological explanation is less obvious, such as the higher inferred Purkinje conduction velocity in diabetes and kidney disease. These associations persisted after adjustment for heart rate and QRS duration, and for diabetes also after adjustment for laboratory values. The literature on conduction in diabetes, however, is itself inconclusive \cite{bertrand2024t2dm,olsen2013zdf}. We note, however, that the inferred Purkinje velocity may explain a feature of the ECG by compensating for a physiological mechanism that is not represented in the model. A more evident example of such compensation is the smaller inferred heart in conditions associated with low ECG voltage, such as cirrhosis and ascites, where attenuation of the ECG by extracardiac fluid, which the model does not represent, is a plausible explanation. An advantage of the physical representation is that such inconsistencies can be identified and interpreted.

\paragraph{Towards higher-fidelity digital twins}
The eikonal model used in PurCA was chosen primarily for its computational efficiency and its accuracy in describing a wide range of ventricular activation sequences, both physiological and pathological. This choice, however, is not too restrictive: the parameters of the eikonal and lead-field models can provide a starting point for the parametrisation of monodomain and bidomain models. With additional physiological assumptions, the inferred models could therefore be used to study complex, non-stationary re-entrant activity, as in fibrillation, the effects of drugs and channelopathies on ionic currents, and extracellular stimulation.

\paragraph{Limitations}
The model represents the ventricles only, without atria, scar or fibrosis, and describes activation by an eikonal model with a relatively simple parametrisation of the conduction system and its abnormalities. Several diseases are therefore represented only indirectly through their effect on the ventricular ECG. Moreover, uncertainty in the inferred parameters is conditional on the assumptions of the physical model and does not necessarily account for model discrepancy. Our validation against invasive electroanatomical maps was limited to a small cohort of patients with LBBB. The pacing model does not explicitly describe the mechanisms of electrical stimulation and capture, and the pacing sites and timing in our CRT study were estimated retrospectively from the recorded paced ECG. Prospective prediction of the response to an intervention, including an assessment of how uncertainty in the physical parameters propagates to the predicted response, remains to be demonstrated. The population analyses were conducted in a single hospital system, using automated ECG statements for conditioning the model and billing codes for defining the diseases. Both are imperfect representations of the clinical conditions, and some of the associations with ECG diagnoses are partly informed by the diagnostic condition used by the generative model. Finally, the first recorded diagnosis does not necessarily coincide with disease onset. The associations presented here are not causal, and their clinical relevance requires further validation.

\medskip
Ultimately, PurCA presents the opportunity to build cardiac digital twins at scale from routine clinical data. This could change not only the number of patients we can process in a study, but also the types of studies that can be conducted with cardiac models. The same framework can be used to follow the evolution of an individual patient, investigate the physiological variability of a disease and perform numerical experiments across virtual populations informed by real clinical data. The physical model provides a common representation through which additional clinical measurements and more detailed physiological models can be incorporated. Extending PurCA to the atria, scar and fibrosis, and validating its predictions in other hospital systems and in prospective cohorts, are important next steps.

\section{Methods}\label{sec:methods}
We build a cardiac digital twin from a 12-lead ECG and a variety of routine measurements a patient may have. We describe the forward model, the simulation database and its neural surrogate, the physics-based variational autoencoder, the inference of individual patients, the cohorts and the statistics. Every setting is given in Supplementary Notes 1--9, which follow the same order.

\subsection{Ethics statement}

MIMIC-IV and its linked ECG, echocardiography and chest radiograph modules are de-identified and were accessed under the PhysioNet credentialed health data use agreement. Their collection was approved by the institutional review board of the Beth Israel Deaconess Medical Center, which waived the requirement for informed consent \cite{johnson2023mimiciv}. The PTB-XL ECG database is openly available \cite{wagner2020ptbxl}. The clinical data and model construction for the CRT patients with electroanatomical maps have been previously described \cite{maffessanti2020influence,pezzuto2021reconstruction}. The original study was approved by the Ethics Committee of Fondazione Cardiocentro Ticino (Lugano, Switzerland) and conducted in accordance with the Declaration of Helsinki. All participants provided written informed consent.

\subsection{Forward model}

\begin{figure}[!tbp]
\centering
\includegraphics[width=\textwidth]{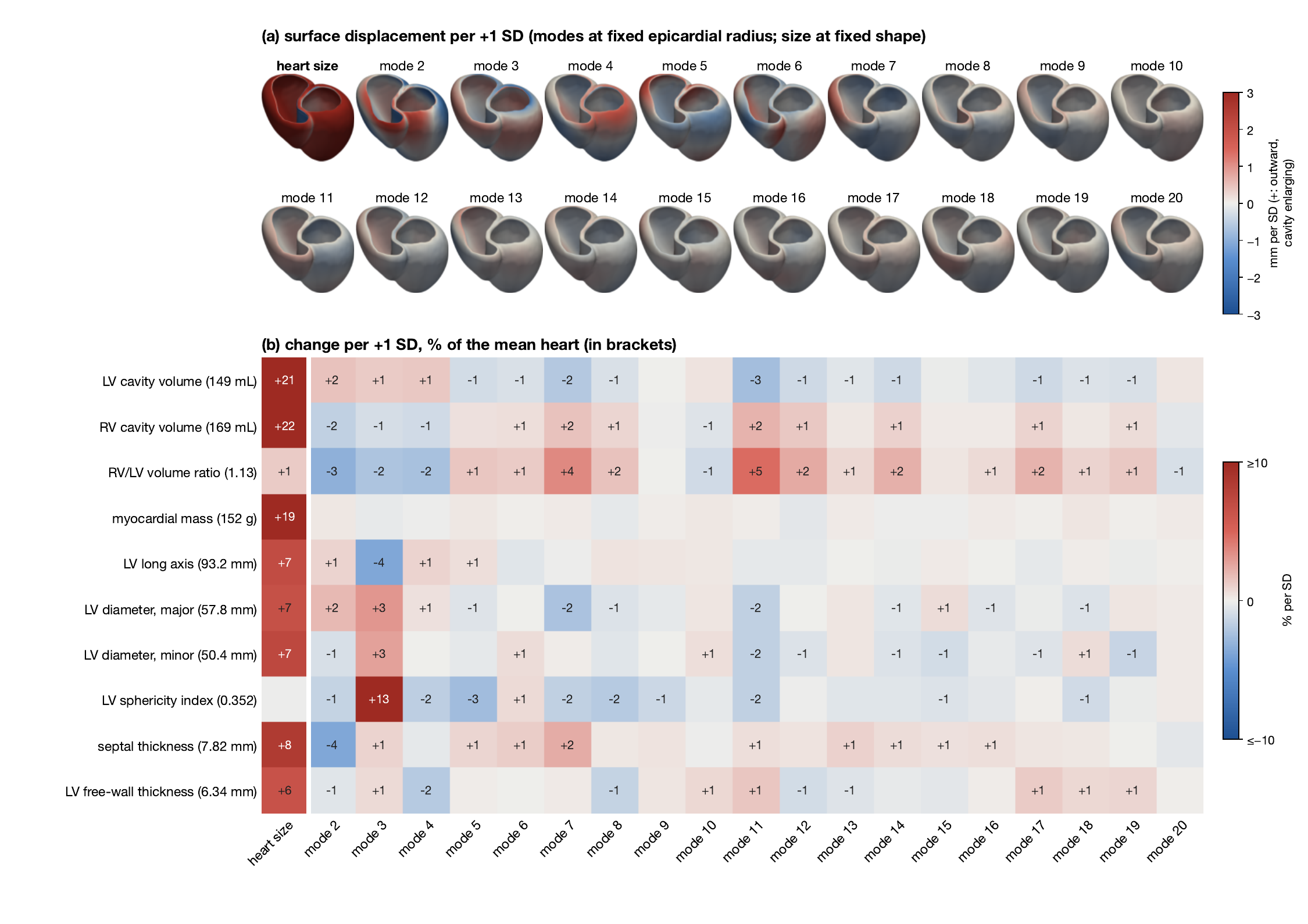}
\caption{Geometric interpretation of the biventricular statistical
shape model \cite{schuler2021ssm}. Modes 2--20 are varied independently at fixed epicardial radius, whereas heart size is varied at fixed shape.
\textbf{(a)} Surface displacement of the atlas-mean heart per positive standard deviation of each parameter (red: outward displacement or cavity enlargement).
\textbf{(b)} Corresponding relative changes in geometric measurements, expressed as percentages of the atlas-mean values (reported in brackets).}
\label{fig:heartmodes}
\end{figure}

\paragraph{Anatomy} A person is described by sex, a torso and a biventricular heart, each generated from a statistical shape model. The heart comes from the biventricular shape model of Schuler et al. \cite{schuler2021ssm}, of which we use the first 20 modes (Fig.~\ref{fig:heartmodes}), and the RV free-wall thickness is set between 1.0 and 3.8 mm, the range measured by computed tomography \cite{lin2008rvwall}. The torso, lungs, subcutaneous fat and the pose of the heart in the chest come from a sex-specific shape model that we built from the chest computed tomography scans of 128 healthy adults (63 men, 65 women), imaged supine with the arms down in two independent cohorts, 80 in Copenhagen \cite{multimodalhc} and 48 in Vienna \cite{quadrahc}. The organs were segmented with MOOSE \cite{shiyamsundar2022moose}, the trunk and lung surfaces were brought into correspondence with Gaussian process morphable models \cite{luthi2018gpmm}, and the heart is represented by the centroid, orientation and size of the ventricles. A principal component analysis of these blocks gives 63 modes for men and 65 for women, of which we use the first 20, explaining 91\% and 92\% of the variance. With 20 modes, the torso of a subject left out of the model is reconstructed with a per-vertex error of 6.4 to 6.6 mm. The same model gives height and weight as linear functions of the torso scores and the ten ECG electrode positions, with the limb electrodes in the Mason-Likar position. The heart size, the radius of the sphere with the volume of the epicardium, is computed from the body through the pose model, plus an offset $\delta$ of up to $\pm$ 6 mm that allows the heart to be larger or smaller than predicted from the atlas. Hearts are meshed with tetrahedra at an edge length of 1 mm \cite{tetgen,dapogny2014mmg}, with rule-based fibres rotating from -60$^\circ$ at the endocardium to +60$^\circ$ at the epicardium \cite{bayer2012fibers} (Supplementary Note 1).

\begin{figure}[!tbp]
\centering
\includegraphics[width=\textwidth]{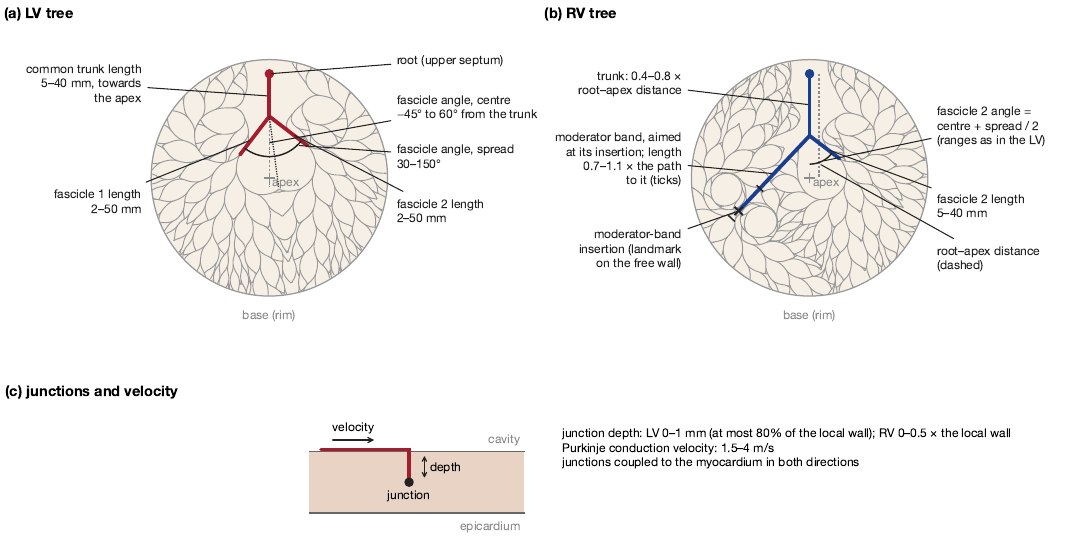}
\caption{Parametrisation of the Purkinje networks. The networks are generated on the flattened ventricular endocardial surfaces (apex at the centre, base at the rim), with parameters set to the centre of their prior ranges. The trunk and fascicles are coloured, and the branches generated by fractal bifurcation are shown in grey.
\textbf{(a)} LV network, parametrised by the trunk length, fascicle lengths and angles.
\textbf{(b)} RV network, with the first fascicle representing the moderator band.
\textbf{(c)} Purkinje--myocardial junction depth and conduction velocity. The junctions are coupled to the myocardium bidirectionally (Supplementary Note~2).}
\label{fig:purkinje}
\end{figure}

\paragraph{Activation} Ventricular activation times $t_{a}$ solve the anisotropic eikonal equation

\begin{equation}
\sqrt{\nabla t_a^{\top} \mathbf{D}\, \nabla t_a} = 1, \qquad \mathbf{D} = v_f^2\, \mathbf{f} \otimes \mathbf{f} + v_s^2\, \mathbf{s} \otimes \mathbf{s} + v_n^2\, \mathbf{n} \otimes \mathbf{n},
\end{equation}

with velocities $v_{f}$, $v_{s}$ and $v_{n}$ along the fibre, across it within the wall and across the wall, solved by the fast iterative method \cite{fu2013fim} in JAX \cite{jax}. Each ventricle has a Purkinje tree grown by fractal bifurcation on the endocardium \cite{sahlicostabal2016purkinje,alvarezbarrientos2025purkinje} from a root on the upper septum: in the LV a trunk that splits into two fascicles, in the RV a trunk, the moderator band and a second fascicle, with lengths, angles and junction depths as parameters (Fig.~\ref{fig:purkinje}). The network conducts at velocity $v_{P}$ and is coupled to the myocardium in both directions through its Purkinje-muscle junctions, which allows a ventricle activated late to be entered backwards through its own junctions. A bundle branch block is modeled as an interventricular delay d = $t_{\mathrm{LV}}$ - $t_{\mathrm{RV}}$ between the two roots, with the rest of the network intact. We represent a pacing lead as a single myocardial node activated at its pacing time, with the roots not activated. For biventricular pacing, the activation time of each node is the minimum of the activation times computed with each lead alone, with the LV activation shifted by the V--V offset. For the eikonal model, this minimum is the exact solution with two point sources. The activation of PurCA model thus depends on the anatomy and 17 parameters: four velocities, twelve tree parameters and the delay (Supplementary Note 2, Supplementary Table 1).

\begin{figure}[!tbp]
\centering
\includegraphics[width=\textwidth]{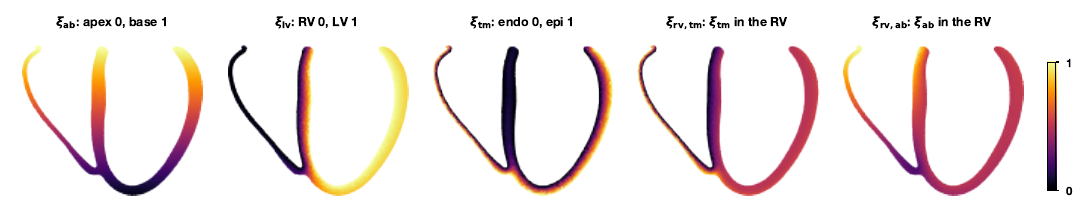}
\caption{The coordinates of the repolarisation gradients. A long-axis section through both ventricles of one atlas heart (RV on the left), coloured by each of the five coordinates $\xi_{k}$ $\in$ [0, 1] along which the action potential duration varies linearly with gradient $\beta_{k}$. $\xi_{\mathrm{ab}}$ is the height below the base plane, $\xi_{\mathrm{lv}}$ the relative distance from the RV to the LV endocardium and $\xi_{\mathrm{tm}}$ the relative distance from the nearest endocardium to the epicardium, which keeps the septum near 0. $\xi_{\mathrm{rv,tm}}$ and $\xi_{\mathrm{rv,ab}}$ are $\xi_{\mathrm{tm}}$ and $\xi_{\mathrm{ab}}$ weighted by the distance from the LV, which gives the RV its own transmural and apex-to-base gradients.}
\label{fig:repol}
\end{figure}

\paragraph{Repolarisation} We model the repolarisation time at each point x of the myocardium as $t_{r}$ = $t_{a}$ + APD, the activation time plus a local action potential duration

\begin{equation}
\mathrm{APD}(\mathbf{x}) = \mathrm{APD}_0 - \alpha \, \big(t_a(\mathbf{x}) - \bar{t}_a\big) + \sum_{k=1}^{5} \beta_k \, \big(\xi_k(\mathbf{x}) - \tfrac{1}{2}\big),
\end{equation}

where $\mathrm{APD}_{0}$ is the mean action potential duration and $\bar{t}_{a}$ the mean activation time of the heart. The term with $\alpha$ shortens the action potential where activation is late, such that early regions repolarise late \cite{franz1987map}. The coordinates $\xi_{k}$ $\in$ [0, 1] run from apex to base, from RV to LV, from endocardium to epicardium, and from endocardium to epicardium and from apex to base within the RV only. Each gradient $\beta_{k}$ is the difference in action potential duration between the two ends of its coordinate (Fig.~\ref{fig:repol}).

For each point in the myocardium, we use the same template for the transmembrane potential, the product of a depolarisation and a repolarisation ramp:

\begin{equation}
V_m(\mathbf{x}, t) = V_{\mathrm{rest}} + V_{\mathrm{amp}} \, \tfrac{1}{2}\Big[1 + \tanh\frac{t - t_a(\mathbf{x})}{\tau_{\mathrm{up}}}\Big] \, \tfrac{1}{2}\Big[1 - \tanh\frac{t - t_r(\mathbf{x})}{\tau_{\mathrm{rec}}}\Big],
\end{equation}

with a resting potential $V_{\mathrm{rest}}$ = -85 mV, an amplitude $V_{\mathrm{amp}}$ = 105 mV and an upstroke width $\tau_{\mathrm{up}}$ = 1 ms. The recovery width $\tau_{\mathrm{rec}}$ sets how gradually each point repolarises, thus controlling the width of the T wave. The repolarisation phase is therefore parametrised with eight variables: $\mathrm{APD}_{0}$, $\tau_{\mathrm{rec}}$, $\alpha$ and the five gradients $\beta_{k}$ (Supplementary Note 3).

\paragraph{ECG} We compute the potential $\phi_{j}$(t) at each ECG electrode j from the transmembrane potential $V_{m}$ with the lead field $Z_{j}$, defined as the potential in the torso when a unit current is injected at that location \cite{pezzuto2017conductivities}.

\begin{equation}
\phi_j(t) = -\int_{H} \boldsymbol{\sigma}_i \nabla Z_j \cdot \nabla V_m(\mathbf{x}, t)\, \mathrm{d}\mathbf{x},
\end{equation}

where H is the myocardium and $\sigma_{i}$ the intracellular conductivity tensor. The body surface is insulated, and the potentials are referenced to their mean over the electrodes. We solve for $Z_{j}$ once per geometry with an unfitted finite element method in which the heart, blood pools, lungs and fat are level-set regions of a torso background mesh \cite{cutfem}, and the ECG of any activation is then a matrix product. The conductivities are those of Pezzuto et al. \cite{pezzuto2017conductivities}, with modifications made once for the whole population before any fit. The torso conductivity is raised from 2.0 to 2.29\,mS\,cm$^{-1}$, within the measured range \cite{keller2010}. The extracellular cross-fibre conductivity is raised from 1.2 to 1.9\,mS\,cm$^{-1}$, a value within published ranges \cite{johnston2020bidomain} at which simulated normal ECGs match the amplitude of the normal ECGs of PTB-XL \cite{wagner2020ptbxl}.

\subsection{Simulation database and neural surrogate}

We sampled the model hierarchically with scrambled Sobol sequences. The design comprised 49,152 geometries, of which 16,384 had a heart-size offset $\delta$ between -6 and +6 mm and the rest $\delta$ = 0, half of them women, with torso and heart scores truncated at $\pm$ 2.5 standard deviations. Each geometry received 64 samples of the conduction and Purkinje parameters over the ranges of Supplementary Table S1, half of them with the interventricular delay at d = 0, to represent normal cases and half with d uniform in [-120, 120] ms to represent bundle branch block. T waves were computed afterwards from the stored activation times and lead fields, with two draws of the repolarisation parameters per simulation. After removing failed geometries and implausible amplitudes, 3,130,026 simulated activation patterns of 48,910 hearts remain, which give 6,260,052 beats. Each beat is cut from -140 to +598 ms around the centre of mass of the QRS complex on a 260-sample grid, in the eight independent leads I, II and V1--V6. The simulations were run on the Alps supercomputer of the Swiss National Supercomputing Centre (CSCS). On nodes with four NVIDIA GH200 GPUs, the activation and ECG of one simulation took 1.9 GPU-seconds on average, and the 3,145,728 simulations took 1,699 GPU-hours in total. The mesh, torso and lead field, built once per geometry on the CPUs of the same nodes, took 28 CPU core-minutes per geometry on average, and 23,250 core-hours for the 49,152 geometries. The entire dataset generation therefore required 506 node-hours.

To further accelerate the forward model evaluation, we trained neural surrogate S, which maps the 68 inputs of a simulation (conduction, delay, RV wall, heart size, sex, 20 heart scores, 20 torso scores and eight repolarisation parameters) to the beat in $\mathbb{R}^{260 \times 8}$. The heart size is a linear function of the 20 heart scores (Supplementary Note~1) and is given to the surrogate explicitly, and the autoencoder parametrises the same 20 scores by the heart size and 19 coordinates at constant size (Supplementary Note~5). It is a residual multilayer perceptron of width 2,048 and eight blocks (71.6 million parameters), trained on the mean squared error of the standardised beat. We use an ensemble of four networks. For the test set, we set apart complete torso-heart pairs with their 64 activations, such that accuracy is measured on held-out hearts. Two smaller networks predict the QRS duration, the QT interval and the T-wave amplitude of a simulated beat, which the normalised waveform error weighs only weakly (Supplementary Note 4).

\subsection{Physics-based variational autoencoder}

We learn a population prior over the physical parameters from 516,564 of the 690,985 MIMIC-IV ECGs with a conditional variational autoencoder \cite{kingma2014vae,sohn2015cvae} whose decoder outputs the set of physical parameters, which enter the surrogate S. Each recording i has a median beat $y_{i}$, an ECG condition $c_{i}$ (one of ten classes from the machine statement), sex $s_{i}$, and, when available, height, weight and the echocardiographic LV end-diastolic diameter (LVEDD), septal and posterior wall thicknesses. Each condition c has its own Gaussian prior over a 64-dimensional latent code z, with a mean $\mu_{c}$ and log-variance $\nu_{c}$ that are trained jointly with the network and do not depend on the ECG,

\begin{equation}
p(\mathbf{z} \mid c) = \mathcal{N}\!\left(\mathbf{z};\, \boldsymbol{\mu}_c,\, \operatorname{diag}\exp(\boldsymbol{\nu}_c)\right).
\end{equation}

The decoder $g_{\phi}$ maps the latent code, a learned embedding $e_{c}$ of the condition and the sex s to the 66 model parameters, $\theta$ = $g_{\phi}$(z, $e_{c}$, s). Since the values of $\theta$ are not constrained to physical values, bounded parameters are obtained by a sigmoid scaled to the range of the simulation database, such that the surrogate is never evaluated outside its training data. The heart size is the size predicted from the torso scores plus the offset $\delta$. The sign of the interventricular delay is fixed by the condition, positive in LBBB, negative in RBBB and zero in normal ECGs, and is left free in the remaining conditions.

The training objective requires the log-likelihood log p($D_{i}$ | $\theta$) of the data $D_{i}$ of recording i given the parameters. $D_{i}$ collects the median beat $y_{i}$, the machine QRS duration, QT interval and T-wave amplitude and, when available, the height, weight and echocardiographic measurements. The log-likelihood is the sum of one term per type of data,

\begin{equation}
\log p(\mathcal{D}_i \mid \boldsymbol{\theta}) = \ell_{\mathrm{ECG}} + \ell_{\mathrm{QRS}} + \ell_{\mathrm{QT}} + \ell_{\mathrm{body}} + \ell_{\mathrm{echo}} + \ell_{\mathrm{anat}},
\end{equation}

where a term is dropped when its measurement is missing. The ECG term is based on the normalised error between the surrogate beat and the recorded beat over a window $\Omega$,

\begin{equation}
e^2_{\Omega}(\boldsymbol{\theta}) = \frac{\sum_{(t, l) \in \Omega} \left(\hat{S}_{tl}(\Phi(\boldsymbol{\theta})) - y_{tl}\right)^2}{\sum_{(t, l) \in \Omega} y_{tl}^2},
\end{equation}

where t indexes the time samples and l the eight independent leads, $\hat{S}_{\mathrm{tl}}$ is the beat predicted by the surrogate and $y_{\mathrm{tl}}$ the recorded median beat. We evaluate the error over the QRS window $\Omega_{Q}$ and the T window $\Omega_{T}$ and treat both as Gaussian log-likelihoods with an effective number of independent samples $N_{\mathrm{eff}}$ and noise levels $\varepsilon_{Q}$ and $\varepsilon_{T}$ per recording. The ECG term of the log-likelihood is therefore

\begin{equation}
\ell_{\mathrm{ECG}} = -N_{\mathrm{eff}} \log \varepsilon_Q - \frac{N_{\mathrm{eff}}\, e^2_{\Omega_Q}}{2 \varepsilon_Q^2} - N_{\mathrm{eff}} \log \varepsilon_T - \frac{N_{\mathrm{eff}}\, e^2_{\Omega_T}}{2 \varepsilon_T^2}.
\end{equation}

$N_{\mathrm{eff}}$ replaces the number of samples because neighbouring samples are correlated and the model error dominates the residual. The other terms of the log-likelihood are Gaussian. The term $\ell_{\mathrm{body}}$ compares height and weight with the prediction of the torso model. The term $\ell_{\mathrm{echo}}$ compares the echocardiographic measurements with the same quantities measured on the meshes, with a bias for the known differences between echocardiography and the magnetic resonance images behind the atlas (LVEDD -6 mm \cite{neisius2020ar}, walls +3.5 mm). The term $\ell_{\mathrm{QRS}}$ compares the machine QRS duration with the predicted one, with a standard deviation of 6 ms, and $\ell_{\mathrm{QT}}$ does the same for the QT interval and T-wave amplitude. The term $\ell_{\mathrm{anat}}$ is a standard normal atlas prior on the anatomy, with soft bounds that keep the anatomy where the surrogate was trained. Supplementary Note 5 gives the details of each term.

The encoder $q_{\psi}$(z | y) receives the median beat y in the same format as the surrogate output, the eight independent leads I, II and V1--V6 on the 260-sample grid, with the samples before the QRS onset masked to remove the P wave. The masked beat is flattened, divided by the standard deviation of all training beats and passed through a residual multilayer perceptron of width 1,024 with four residual blocks. Each residual block applies layer normalisation, a linear layer, a GELU activation and a second linear layer, and adds the result to the block input. The surrogate is built from the same blocks. The encoder returns the mean and log-variance of a Gaussian distribution over z and the log noise levels log $\varepsilon_{Q}$ and log $\varepsilon_{T}$ of the record. The encoder does not receive the condition, the sex or any other measurement, which enter only through the prior and the decoder. We maximise

\begin{equation}
\mathcal{L} = \sum_{i} \left( \mathbb{E}_{q_\psi(\mathbf{z} \mid \mathbf{y}_i)} \left[ \log p\left(\mathcal{D}_i \mid g_\phi(\mathbf{z}, \mathbf{e}_{c_i}, s_i)\right) \right] - \beta\, \mathrm{KL}\left( q_\psi(\mathbf{z} \mid \mathbf{y}_i) \,\Vert\, p(\mathbf{z} \mid c_i) \right) \right)
\end{equation}

with $N_{\mathrm{eff}}$ = 200 and $\beta$ ramped to 0.8 \cite{higgins2017betavae}, after a warm-up on earlier per-record fits. The QRS and T-wave terms train separate heads of the decoder, which prevents the T wave from degrading the fit of the QRS complex. We split by patient into 516,564 training and 174,421 held-out recordings. To generate a person with a given condition, sex, height, weight and echocardiogram, we draw 4,096 codes from the condition prior, weight them by the body and echo likelihoods, resample one and simulate it in full.

\subsection{Inference for individual patients}

For a patient with ECG y, condition c, sex s and a set R of measurements, we sample

\begin{equation}
p(\mathbf{z}, \varepsilon_Q, \varepsilon_T \mid \mathcal{D}) \propto p(\mathbf{z} \mid c)\, p(\varepsilon_Q)\, p(\varepsilon_T)\, \exp\!\left( \ell_{\mathrm{ECG}} + \ell_{\mathrm{QRS}} + \ell_{\mathrm{anat}} + \textstyle\sum_{k \in \mathcal{R}} \ell_k \right)
\end{equation}

where $\ell_{k}$ are the log-likelihood terms of the measurements available for the patient, k $\in$ R $\subseteq$ \{body, echo\}, defined as in training. The QT and T-wave amplitude terms of training are not used in the patient fits. The noise levels $\varepsilon_{Q}$ and $\varepsilon_{T}$ of the QRS and T-wave terms are not fixed in advance. They are sampled jointly with z under the priors p($\varepsilon_{Q}$) and p($\varepsilon_{T}$), such that the fit itself estimates how the model reproduces each part of the beat. The decoder, condition priors, surrogate and conductivities are kept fixed, and we sample by Hamiltonian Monte Carlo \cite{neal2011hmc} with 16 chains per patient started from the encoder and 50 draws per chain. We set $N_{\mathrm{eff}}$ = 12 in every patient fit, the value at which the 90\% posterior intervals of synthetic patients covered the truth at close to the nominal rate. Each patient is fitted with increasing sets of measurements: the ECG with sex and condition (rung 0), with height and weight added (rung 1) and with echocardiography added (rung 2). In the validation on synthetic patients, two further rungs add the true heart shape (rung 3) and then the true torso (rung 4). In the analysis of ECGs spread over time for a single patient, all signals are sampled jointly by Hamiltonian Monte Carlo as in the single-ECG fits, with one latent code per ECG. Every code is decoded with the catch-all condition, and the fit therefore receives no information on whether an ECG presents a bundle branch block. The decoded parameters of each ECG, in their unconstrained form, are drawn towards the patient's mean over all ECGs over time by a Gaussian prior term with a standard deviation of 0.05 for the anatomy and of 0.5 for the conduction and repolarisation parameters. The LV--RV delay has no such prior and is free to change between ECGs. Height, weight and echocardiography enter the likelihood once per patient (Supplementary Note 6).

Where activation maps or paced beats are compared, the fit is refined with full simulations, since an optimiser could potentially exploit the surrogate's error. The mesh, torso and lead field of a posterior draw are built once and kept fixed. The conduction, Purkinje, delay and repolarisation parameters are then optimised by Levenberg-Marquardt iterations or by CMA-ES \cite{hansen2001cma} on the waveform error with $N_{\mathrm{eff}}$ = 20 and the QRS-duration term, with the QRS durations of the simulated and recorded beats measured by the spatial-velocity detector described under Metrics and statistics. In every fit the conductivities, the amplitude of the transmembrane potential template and the lead field model are fixed and no gain is applied to the ECG. An amplitude mismatch therefore remains a model error.

\paragraph{CRT patients with electroanatomical maps} The seven patients are fitted at three levels of data: on three atlas hearts drawn from the posterior given the ECG and sex, on three drawn given also the LV dimensions (end-diastolic diameter and septal and posterior wall thicknesses measured on the segmented heart, as no echocardiogram is available for these patients), and on the patient's own heart and torso, segmented from magnetic resonance images \cite{pezzuto2021reconstruction}, with the lead field of that torso. On every level, the conduction parameters and the LV delay are refitted by CMA-ES with full simulations, with eight restarts per heart, and we report the medoid restart (Supplementary Note 6).

\paragraph{CRT patients in MIMIC} For each patient, the heart and torso are built from the posterior mean of the autoencoder-based fit to the pre-implant ECG with height, weight and echocardiography (rung 2), and its conduction, Purkinje, delay and repolarisation parameters are refined on the same ECG with full simulations as described above. The paced beats are then simulated on this heart with a pacing model that has no free physiological parameters. Each pacing lead activates one myocardial node, and the Purkinje network is reached retrogradely through the Purkinje-muscle junctions. The candidate RV sites are the RV apex, taken as the node closest to the centroid of the most apical 5\% of the RV endocardium, and eight nodes of the septal RV endocardium, defined as the RV endocardial nodes within 18 mm of the LV endocardium and above 15\% of the apex-to-base height. The candidate LV sites are 40 nodes of the LV free-wall epicardium, between 5\% and 95\% of the apex-to-base height and outside the 90$^\circ$ sector that faces the RV. The septal and LV nodes are chosen by farthest-point sampling, which spreads them evenly over each region. The offset between the leads is scanned from -40 to +60 ms, which covers the programmed delay and the difference in capture latency of the two leads \cite{herweg2010}. Each configuration is scored on the paced beats without gain or time shift, and the best configuration is located separately for each paced recording. The result therefore measures whether some placement of the leads within the model reproduces the paced ECG. We report the recordings of each patient's modal paced morphology, and compare with RV and LV pacing alone. In a supplementary analysis of seven patients with chest films, the pose of the heart is fitted jointly to the ECG and to the cardiac silhouette segmented from the frontal and lateral films with FleXray \cite{butoi2026flexray}, and the conduction is refitted in the new pose (Supplementary Note 6).

\subsection{Data and cohorts}

The population data come from MIMIC-IV-ECG \cite{mimicivecg}, linked to MIMIC-IV 3.1 \cite{johnson2023mimiciv}, MIMIC-IV-ECHO \cite{mimicivecho} and, for the CRT cohort, MIMIC-CXR-JPG \cite{mimiccxrjpg}, obtained from PhysioNet \cite{goldberger2000physionet} under credentialed access. For every ECG we take sex, age, the nearest height and weight within 30 days, the nearest transthoracic echocardiogram within 7 days and the machine QRS duration. Median beats are built after band-pass filtering and R-peak detection with NeuroKit2 \cite{neurokit2}, aligned like the simulated beats and resampled onto the surrogate's grid. The condition of each ECG is assigned from the automated machine statement of the recording, by text matching in a fixed order: normal (sinus rhythm with the statement ``normal ECG'' and without ``abnormal''), complete LBBB, complete RBBB, left anterior fascicular block, left posterior fascicular block, incomplete LBBB, incomplete RBBB, intraventricular conduction delay and LVH. An ECG that matches none of these nine conditions is assigned the catch-all condition, which has its own learned prior in the autoencoder and allows any LV--RV delay between -120 and 120 ms. We include every ECG of a patient with known sex and age that is neither paced nor in atrial fibrillation: of 701,108 such ECGs from 156,256 patients, median beats are obtained for 690,985 ECGs from 155,675 patients (Supplementary Note 7).

\paragraph{Bundle branch block over time} We select patients whose machine statements change from a normal ECG to a complete LBBB or RBBB. The first ECG with the block marks the diagnosis. The block must appear on at least two ECGs, no normal ECG may follow it, and the patient must have at least two ECGs in the two years before the diagnosis and at least two in the two years after it. We exclude patients with a paced ECG before the diagnosis, an akinetic or dyskinetic segment on echocardiography up to one year after it, or valve replacement, bypass surgery or an admission coded with acute myocardial infarction between the last normal ECG and 30 days after the diagnosis. Each patient is matched by sex, age and number of ECGs to one control with at least two normal ECGs and no block. The cohort comprises 64 patients with LBBB, 152 with RBBB and 216 controls, with 4,219 ECGs recorded within two years of the diagnosis (at most 16 per patient).

\paragraph{PTB-XL} From PTB-XL version 1.0.3 \cite{wagner2020ptbxl} we take one ECG per patient without pacing, atrial fibrillation or flutter, or pre-excitation, and group them by the cardiologists' diagnostic statements. PTB-XL records with every diagnostic statement the cardiologists' confidence in it as a likelihood from 0 to 100\%. Each ECG is assigned the first of the following statements with a likelihood of at least 50\%: complete LBBB, complete RBBB, left posterior fascicular block, left anterior fascicular block, incomplete RBBB and LVH. Normal ECGs have the normal statement at likelihood at least 80\% and none of the others. All abnormal ECGs and 3,000 normal ones (all those with height and weight, and a random set of the rest) give 7,068 ECGs. Median beats are built as for MIMIC-IV, and the QRS duration is the global QRS duration of the 12SL algorithm from PTB-XL+ \cite{strodthoff2023ptbxlplus}. Every ECG is fitted with the catch-all condition, the sampler settings of the MIMIC-IV fits and without height, weight or echocardiography. The height and weight that the fits infer from the ECG are compared with three baselines fitted on PTB-XL itself with tenfold cross-validation over its stratified folds: sex alone, sex and age, and a ridge regression on 20 principal components of the beat with sex and age.

\paragraph{Cardiac resynchronisation therapy in MIMIC} We identify CRT implants by procedure code and include patients with height and weight, a non-paced ECG in the year before, a paced ECG in the year after and an LV ejection fraction within one year before and 90 to 545 days after the implant. Of the 91 patients selected in this way, 89 have their pre-implant ECG in the fitted set and 54 of these show a complete LBBB. Of these 54, 52 have at least one paced median beat, and all 52 are taken through the full-simulation and pacing fits without selection. One fails because the Purkinje network cannot be grown on the fitted heart, also after remeshing, and five have only paced beats that resemble the intrinsic beat, such that Fig.~\ref{fig:pacing} reports 46. Pacing artefacts are removed from the recorded paced beats before any comparison, since the model does not simulate the stimulus (Supplementary Note 7).

\paragraph{CRT patients with electroanatomical maps} Seven patients with LBBB by the Strauss criteria \cite{strauss2011lbbb} who received CRT at Fondazione Cardiocentro Ticino (Lugano, Switzerland) \cite{maffessanti2020influence,pezzuto2021reconstruction} have segmented surfaces of the heart and torso, a 12-lead ECG and NOGA electroanatomical maps of the LV endocardium, in five also of the RV. An eighth patient with myocardial scar is excluded, since the model does not include scar. The patient's own heart is the atlas heart used for all cases, but morphed onto the segmented surfaces from MRI.

\subsection{Metrics and statistics}

Two beats are compared by the normalised root-mean-square error $e_{\Omega}$ of the equation above over the eight independent leads. QRS duration is measured on simulated and recorded beats by the same detector. The detector computes the spatial velocity of the beat, the root mean square over the eight independent leads of the time derivative of the potential, smoothed by a Savitzky--Golay filter over 14 ms. QRS onset and offset are the first samples on either side of the peak of the root-mean-square amplitude at which the spatial velocity stays below 8\% of its maximum for 8 ms (12\% when no offset is found), refined to sub-sample position by linear interpolation. For synthetic patients we report per parameter group the error of the posterior mean in prior standard deviations and the coverage of the 90\% posterior intervals. Activation maps on different anatomies are compared on the atlas mean heart, after mapping by a harmonic extension of the surface displacement. NOGA points are matched to the nearest node of the model surface after rigid registration, and we report the Pearson correlation of activation times per map (Supplementary Note 8).

\paragraph{Phenome-wide association} For every patient with at least one MIMIC-IV admission we take the earliest of the 690,985 ECGs with a median beat (125,475 patients). Its 70 model parameters, the 66 decoded parameters and four measures of the decoded anatomy (the heart size and the LVEDD, septal and posterior wall thicknesses of the mesh), are obtained by decoding the encoder's posterior mean with the condition from the machine statement. We follow the phenome-wide association design of Denny et al. \cite{denny2010phewas,denny2013phewas}, with diagnoses mapped to PhecodeX \cite{phecodex}. For each phecode with at least 200 cases, each standardised parameter enters a logistic regression of the disease on age, sex and that parameter, with Firth's penalty where needed \cite{firth1993}. We report the signed z statistic with Bonferroni correction over all tests. Because the torso shape model is sex-specific, the torso modes are in addition tested in women and in men separately, with the same regression without the sex term, shown in Fig.~\ref{fig:phewas}.

\paragraph{Parameters before diagnosis} The analysis uses the patients and index ECGs of the phenome-wide association, and follow-up starts 30 days after the index ECG (time zero). For each disease we exclude patients coded with that disease before time zero. The event is the first later admission carrying the code. Patients without the event are followed until their last admission, for at most 10 years, and count as event-free up to that time (right censoring). We fit ridge-penalised Cox models with age, sex and the machine ECG measurements, with and without the 70 parameters, and compare Harrell's C of out-of-fold risk scores in 5-fold patient-level cross-validation. The gain is the mean over the five folds of the difference in C between the two models, with a 95\% confidence interval from Student's t distribution with 4 degrees of freedom. As a physics-free comparison we replace the parameters by the 66 principal components of the beat. Sensitivity analyses exclude events in the first year and restrict the cohort to patients not used to train the autoencoder. Hazard ratios per standard deviation come from Cox models of one parameter adjusted for the reference covariates. The key parameters of each of the 12 prespecified endpoints are the three chosen most often by a forward selection of named parameters inside each training fold, and of the other diseases the single parameter with the largest score statistic. For 983 phecodes with at least 200 new cases, a likelihood-ratio test shows whether the parameters add information beyond the reference model. For the Purkinje velocity, we refit the hazard ratios adjusted also for creatinine, potassium, calcium and glucose measured around the ECG (62,770 patients) (Supplementary Note 8). To measure how specific the changes are, every patient of the cohort is scored out of fold by the model of each endpoint, including the patients excluded from that endpoint as prevalent cases, and we correlate between endpoints the shift in risk score from adding the parameters. Sensitivity at 90\% specificity compares a diagnosis within 5 years against patients free of it with at least 5 years of follow-up.

\subsection{Statistical analyses}

We report medians with interquartile ranges unless stated otherwise. Activation maps are compared by the Pearson correlation of activation times, and monotone associations by Spearman's $\rho$. The separation of left from right bundle branch block is measured by the area under the receiver operating characteristic curve. In the phenome-wide association, each parameter is standardised and tested by a logistic regression of the disease on age, sex and the parameter, with Wald z statistics and a Bonferroni threshold over 85,610 tests (|z| $>$ 5.0). Cox models are fitted by Newton iterations with a ridge penalty. Discrimination is measured by Harrell's C of out-of-fold risk scores in 5-fold cross-validation grouped by patient. The gain from the parameters is the mean of the paired fold differences with a 95\% interval from the t distribution with 4 degrees of freedom. The likelihood-ratio tests over the 983 phecodes use the Bonferroni threshold p $<$ 0.05/983. The three levels of data in Fig.~\ref{fig:crt} are compared pairwise by Wilcoxon signed-rank tests on the correlations of the medoid fits of the seven patients, with Holm correction over the three comparisons. Analyses used Python 3.14 with NumPy 2.5, SciPy 1.18, scikit-learn 1.9, pandas 3.0, PyTorch 2.11 and 2.14 (Supplementary Note 9) and JAX 0.11.

\subsection{Implementation}

The simulation pipeline is written in Python with JAX \cite{jax} for the eikonal solver, and NGSolve \cite{ngsolve} and ngsxfem \cite{ngsxfem} for the lead field computation. The neural networks and samplers are written in PyTorch \cite{paszke2019pytorch}. The simulation database was generated on the Alps supercomputer of the Swiss National Supercomputing Centre, and the surrogate and the autoencoder were trained on one NVIDIA GeForce RTX 5090 GPU (Supplementary Note 9).

\section*{Data availability}

MIMIC-IV, MIMIC-IV-ECG, MIMIC-IV-ECHO and MIMIC-CXR-JPG are available to credentialed users from PhysioNet \cite{johnson2023mimiciv,mimicivecg,mimicivecho,mimiccxrjpg,goldberger2000physionet}, and PTB-XL is openly available \cite{wagner2020ptbxl}. The electroanatomical maps and imaging of the CRT patients cannot be shared because of patient privacy. The simulation database, the trained surrogate and the trained autoencoder will be made publicly available upon publication.

\section*{Code availability}

The code for the simulation pipeline, the surrogate, the autoencoder and the patient fits will be made publicly available upon publication.

\section*{Author contributions}

FSC and SP conceptualised and implemented the research. FSC generated the first draft of the manuscript and both reviewed the final version.

\section*{Competing interests}

None

\section*{Acknowledgements}
S.P.\ acknowledges support from the European Research Council (ERC) under the European Union's Horizon Europe research and innovation programme (Grant agreement No.~101230597, awarded to S.P.).
S.P.\ also acknowledges support from the CSCS Swiss National Supercomputing Centre (project no.~lp157) and the SNSF--FWF project ``CardioTwin'' (no.~214817).

F.S.C.\ acknowledges support from the FONDECYT Regular 1251394 project funded by ANID. This work was also supported by the ANID Millennium Science Initiative Program (ICN2021\_004) and the National Center for Artificial Intelligence CENIA (FB210017, Basal ANID).

\clearpage
\setcounter{section}{0}\setcounter{figure}{0}\setcounter{table}{0}\setcounter{equation}{0}
\renewcommand{\theequation}{S\arabic{equation}}\renewcommand{\theHequation}{S\arabic{equation}}
\renewcommand{\thetable}{S\arabic{table}}\renewcommand{\theHtable}{S\arabic{table}}
\renewcommand{\thefigure}{S\arabic{figure}}\renewcommand{\theHfigure}{S\arabic{figure}}
\renewcommand{\theHsection}{S\arabic{section}}
\begin{center}{\LARGE\bfseries Supplementary Information}\end{center}
\bigskip
\noindent{\large\bfseries Contents}\par\medskip
\noindent\begin{tabularx}{\textwidth}{@{}X@{\hspace{1.5em}}r@{}}
Supplementary Fig.~S1. Synthetic conditioning study & \pageref{S:sfig:synth}\\
Supplementary Fig.~S2. Paced ECG fits of the MIMIC-IV CRT patients & \pageref{S:sfig:pacing}\\
Supplementary Fig.~S3. External validation on PTB-XL & \pageref{S:sfig:ptbxl}\\
Supplementary Table~S2. Phenome-wide associations against published evidence & \pageref{S:stab:phewaslit}\\
Supplementary Tables~S3--S4. ECG conditions from the machine statements and CRT procedure codes & \pageref{S:tab:statements}\\
[0.6em]
Supplementary Note~1. Anatomical model & \pageref{S:sec:anatomy}\\
Supplementary Note~2. Electrophysiology model & \pageref{S:sec:ep}\\
\quad Table~S1. Parameters and their ranges in the simulation database & \pageref{S:tab:params}\\
Supplementary Note~3. Repolarisation and the 12-lead ECG & \pageref{S:sec:repol}\\
Supplementary Note~4. Simulation database and neural surrogate & \pageref{S:sec:surrogate}\\
Supplementary Note~5. Physics-based variational autoencoder & \pageref{S:sec:vae}\\
Supplementary Note~6. Inference for individual patients & \pageref{S:sec:inference}\\
Supplementary Note~7. Data and cohorts & \pageref{S:sec:data}\\
Supplementary Note~8. Metrics and statistics & \pageref{S:sec:stats}\\
Supplementary Note~9. Implementation & \pageref{S:sec:impl}\\
Supplementary References & \pageref{S:refs}\\
\end{tabularx}
\bigskip

\section*{Supplementary Figures}

\begin{figure}[!tbp]
\centering
\includegraphics[width=\textwidth]{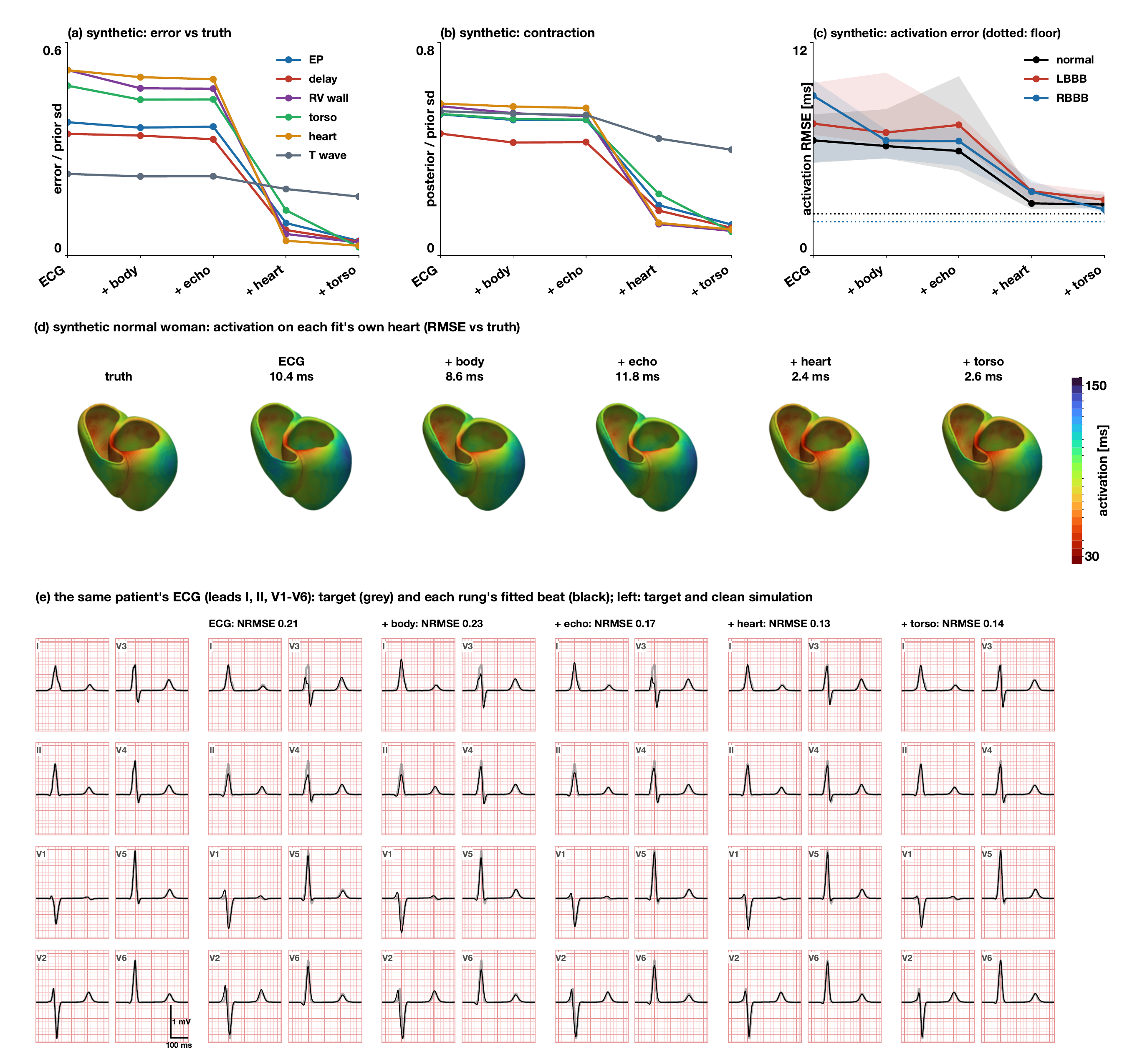}
\caption{\suppcapA}
\label{S:sfig:synth}
\end{figure}

\begin{figure}[!tbp]
\centering
\includegraphics[width=\textwidth]{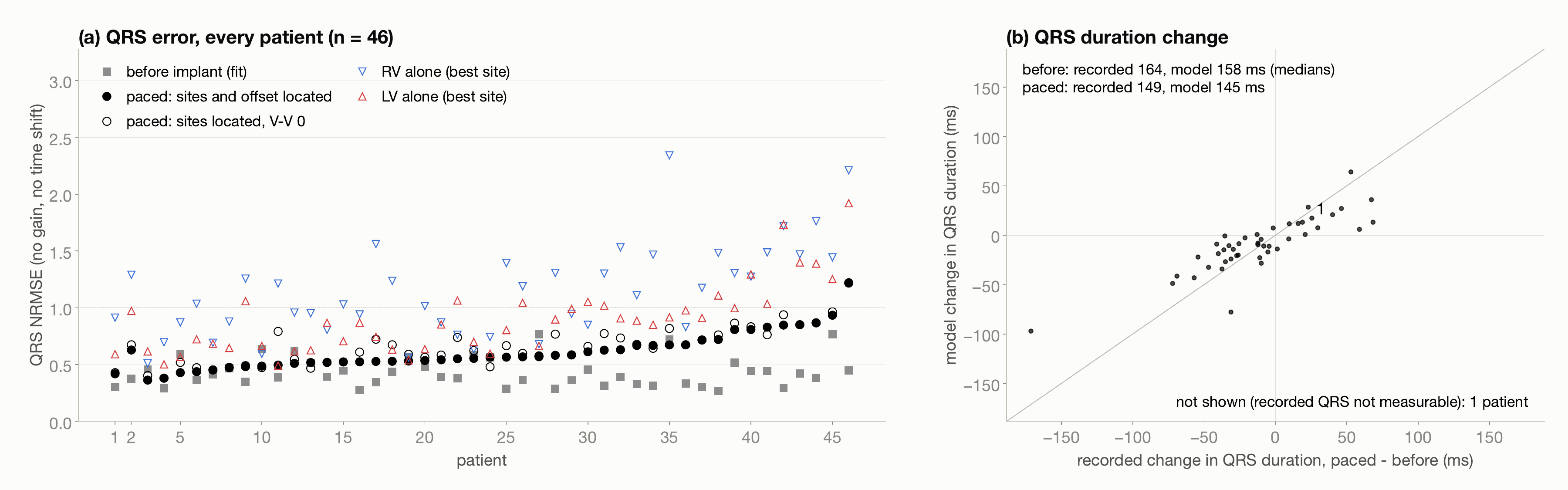}
\caption{Paced ECG fits of the 46 MIMIC-IV CRT patients of Fig.~5 of the main text. (a) QRS NRMSE of every patient (patients 1 and 2 as in Fig.~5, the rest ordered by the paced error), without gain or time shift: pre-implant fit (median 0.39, IQR 0.34--0.48), paced with the located sites and offset (0.56, 0.52--0.67), with the sites located and V--V 0 (0.65), and with the RV (1.08) or the LV lead alone (0.87), each at its best site. Biventricular pacing fits better than RV pacing alone in all 46 patients and than LV pacing alone in 45. (b) Change in QRS duration with pacing, recorded against model, both measured with the same detector (one patient with an unmeasurable recorded paced QRS is not shown).}
\label{S:sfig:pacing}
\end{figure}

\begin{figure}[!tbp]
\centering
\includegraphics[width=\textwidth]{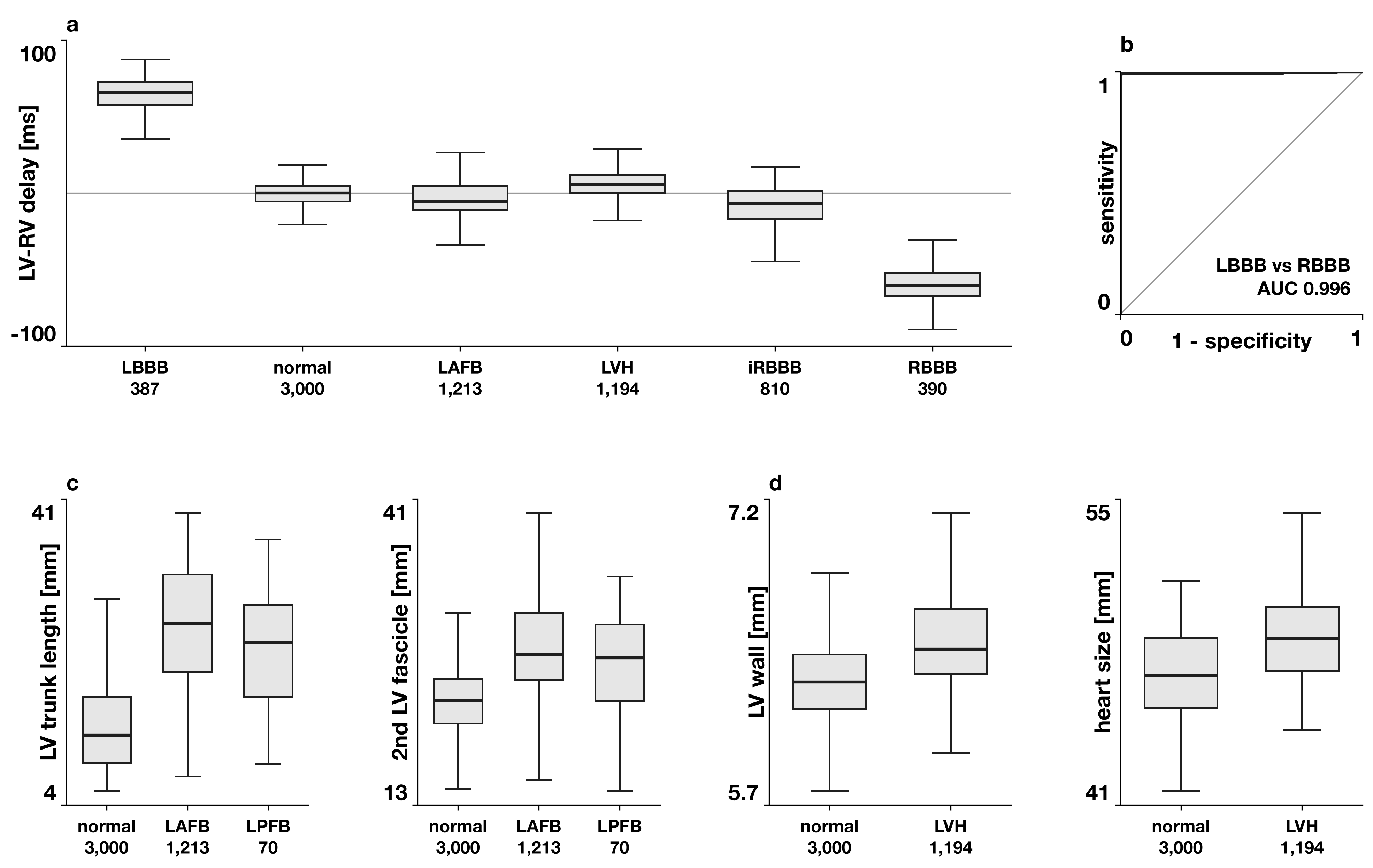}
\caption{\suppcapC}
\label{S:sfig:ptbxl}
\end{figure}

\clearpage

\section*{Supplementary Tables}

\setcounter{table}{1}%
\begingroup\footnotesize
\setlength{\tabcolsep}{3pt}
\begin{longtable}{@{}p{0.15\textwidth}p{0.22\textwidth}p{0.36\textwidth}p{0.10\textwidth}p{0.11\textwidth}@{}}
\caption{Associations of the phenome-wide scan against published evidence. Model: the parameters with the largest $|z|$ (per standard deviation, adjusted for age and sex, positive when higher in cases). Agreement: whether the literature supports the direction and the reading of the main text.}\label{S:stab:phewaslit}\\
\toprule
Condition (cases) & Model ($z$) & Published evidence & Agreement & References\\
\midrule\endfirsthead
\toprule
Condition (cases) & Model ($z$) & Published evidence & Agreement & References\\
\midrule\endhead
\bottomrule\endfoot
\multicolumn{5}{@{}l}{\textit{Conduction disease and ischaemia}}\\
LBBB (2,255) & LV later than RV ($+65$), septum ($+45$), LVEDD ($+36$), posterior wall ($+27$) & Invasive maps: RV activated first, slow transseptal conduction, late LV. LBBB comes with LV enlargement and causes LV remodelling. No extra LV mass with LBBB in hypertension, and the lateral wall thickens more than the septum in paced dogs. & Supported, septum not & \cite{S:vassallo1984lbbb,S:auricchio2004lbbb,S:schneider1979lbbb,S:vernooy2005lbbb,S:vaillant2013lbbbcm,S:li2004lbbblife}\\
RBBB (1,888) & RV later than LV ($-59$), RV tree layout, RV delay already before the label (serial fits) & Incomplete RBBB predicts new complete RBBB, part of incomplete blocks progress within 5 years. & Supported & \cite{S:bussink2013rbbb,S:alventosa2019rbbb,S:schneider1980rbbb}\\
Myocardial infarction (16,505) & LVEDD ($+31.5$), LV tree ($-31$), phase-3 time ($+28$) & LV dilatation in approximately 30\% after reperfused infarction, QTc prolonged after infarction. Purkinje fibres survive in infarcts and take part in VT. The tree shift is the model absorbing scar. & Supported, tree partly & \cite{S:bolognese2002remodel,S:pfeffer1990remodel,S:schwartz1978qtmi,S:bogun2006purkinje,S:friedman1975purkinje}\\
\multicolumn{5}{@{}l}{\textit{Structural heart disease}}\\
Heart failure (21,986), systolic HF (9,622) & LVEDD ($+48$, $+57$), posterior wall ($+39$, $+44$) & Eccentric hypertrophy (dilated LV, raised mass) in 86\% of patients with reduced ejection fraction. & Supported & \cite{S:Nauta2020,S:Konstam2011}\\
Dilated cardiomyopathy (621) & LVEDD ($+26$), walls ($+16$ to $+19$) & Voltage follows LV diameter ($r = 0.63$), walls stay normal while mass rises. & Partly (walls) & \cite{S:Fukaya2017}\\
Hypertrophic cardiomyopathy (509) & Posterior wall ($+11.6$), heart size ($+11$), APD dispersion ($-11$) & Voltage relates weakly to wall thickness ($r$ 0.21--0.30), T-wave changes track apical hypertrophy on MRI, QT dispersion from depolarisation. & Partly & \cite{S:Montgomery2005,S:Delcre2013,S:Dumont2006,S:Kawasaki2003}\\
Aortic stenosis (2,781) & Heart size ($+16$), LVEDD ($+14$), posterior wall ($+12$) & ECG voltage criteria detect the LV hypertrophy of aortic valve disease against MRI. & Supported & \cite{S:Buchner2009}\\
Atrial fibrillation (21,659) & LVEDD ($+29$), LV tree ($-28$) & LV wall thickness and function predict AF, arrhythmia-induced cardiomyopathy. No direct evidence that AF alone dilates the LV, comorbid heart failure likely. & Partly & \cite{S:Vaziri1994,S:Gopinathannair2015}\\
Amyloidosis (656) & None significant & Walls thicken while QRS voltage falls (voltage/mass $r = -0.79$), low voltage common in all main types. & Supported (null expected) & \cite{S:Carroll1982,S:Cyrille2014}\\
Pulmonary hypertension (4,302) & LVEDD ($+13$), posterior wall ($+11$), RV wall $+1.5$ & Group 2 (left heart disease) the commonest in hospital cohorts, ECG criteria insensitive to RV hypertrophy. & Supported & \cite{S:Wijeratne2018,S:Strange2012,S:Whitman2014}\\
Pericardial effusion (778) & Weak ($|z| < 6$) & ECG signs have 1--17\% sensitivity, low voltage mainly with tamponade. & Supported (weak expected) & \cite{S:Eisenberg1996,S:Bruch2001}\\
\multicolumn{5}{@{}l}{\textit{Electrolytes, kidney and diabetes}}\\
Hypokalaemia (8,991) & Phase-3 repolarisation time ($+23$) & Low potassium prolongs the action potential, QTc and T-wave flattening rise as potassium falls (79,599 patients). & Supported & \cite{S:weiss2017hypohyperkalemia,S:kildegaard2024hypokalemia}\\
Hyperkalaemia (8,922) & Shape mode ($-18$), heart size beyond body ($-15$), APD dispersion ($-15$) & Peaked T from uniform APD shortening, peaked T in approximately a third of patients with K$^+$ above 6\,mmol/L. Nothing on heart size (renal confounding). & Partly & \cite{S:weiss2017hypohyperkalemia,S:montague2008hyperkalemia,S:freeman2008hyperkalemia}\\
End-stage renal disease (4,009) & Shape modes ($-20$, $-16$), APD dispersion ($-18$), Purkinje velocity ($+15$) & LV hypertrophy in 70--75\% on echo. Fluid overload lowers QRS voltage, which rises after dialysis: the signal is the volume conductor. & Partly & \cite{S:foley1995esrd,S:nube2018lvgeometry,S:astan2015hemodialysis,S:drighil2007qrs}\\
Type 2 diabetes (30,148) & Purkinje velocity ($+32$, $+31$ with heart rate, $+37$ with heart rate and QRS duration), the obesity torso mode (mode 1, women $+32$, men $-35$) & Slightly narrower QRS ($-1.8$\,ms) in type 2 diabetes in UK Biobank, longer corrected QRS in type 1 diabetes, slower conduction in diabetic rats. & Mixed, hypothesis & \cite{S:bertrand2024t2dm,S:isaksen2018t1d,S:olsen2013zdf,S:nygren2007diabetic}\\
\multicolumn{5}{@{}l}{\textit{Body habitus, lungs and illness state}}\\
Obesity (18,899) & Torso mode 1, which follows BMI (women $+50$, men $-53$, opposite signs of the two sex-specific atlases) & Horizontal heart (long axis $25^\circ$ against $38^\circ$ on CT) and leftward axis, low voltage in a minority, reversed by weight loss. & Supported & \cite{S:Sathananthan2015,S:Fraley2005,S:Alpert2001}\\
Sleep apnoea (13,260) & The obesity torso mode (mode 1, women $+28$, men $-33$) & Weight is the main risk factor (10\% weight gain, six-fold odds). & Supported (confounded) & \cite{S:Peppard2000}\\
COPD (14,983) & Torso mode 1 opposite to obesity (women $-6$, men $+10$), strongest torso modes 2 in women ($-27$) and 5 in men ($+25$), heart shape ($+19$) & Vertical P axis, clockwise rotation, low limb-lead voltage, smaller LV with emphysema on MRI. & Supported & \cite{S:Thomas2011,S:Holtzman2011,S:Barr2010}\\
Smoking (18,235), lung cancer (3,804) & COPD-like leaner-torso modes (smoking: mode 2 in women $-29$, mode 1 in men $+19$) & Smokers weigh less, no study specific to lung cancer. & Partly & \cite{S:Chiolero2008}\\
Cirrhosis (5,072), ascites (4,695) & Heart size beyond body ($-26$, $-29$), heart size ($-22$, $-27$) & QRS voltage lower with ascites and recovers after its removal in one series, not in another, cirrhotic hearts have thicker walls and larger chambers: the small heart reflects the lower voltage. & Supported (volume conductor) & \cite{S:CichozLach2015,S:Madias2007,S:Pozzi1997}\\
Sepsis (12,519) & Heart size beyond body ($-24$), APD ($-19$, $+12$ after heart-rate adjustment) & Oedema halves QRS amplitude, low voltage in 27\% early in sepsis, APD shortens with rate (approximately 23\,ms per 100\,ms of cycle length). & Supported (volume conductor, APD from heart rate) & \cite{S:Madias2001,S:Na2024,S:Rich2002,S:Franz1988}\\
\end{longtable}
\endgroup

\begin{longtable}{@{}p{0.2\textwidth}p{0.5\textwidth}rr@{}}
\caption{ECG condition from the MIMIC-IV-ECG machine statement. The 18 statement fields of each recording are joined and lower-cased, and each pattern is a substring match ($*$ matches any characters). Recordings matching an exclusion are not in the cohort. The conditions are tested in the order listed and the first match sets the condition. ECGs and patients are counted in the fitted set of 690,985 ECGs from 155,675 patients, where a patient can contribute ECGs to several conditions.}\label{S:tab:statements}\\
\toprule
Condition & Statement patterns & ECGs & Patients \\
\midrule
\endfirsthead
\toprule
Condition & Statement patterns & ECGs & Patients \\
\midrule
\endhead
\bottomrule
\endfoot
\multicolumn{4}{@{}l}{\emph{Excluded (any field)}} \\
Paced & \texttt{pac*ed rhythm}, \texttt{pacemaker} or \texttt{paced} & & \\
Atrial fibrillation & \texttt{atrial fibrillation} & & \\
\midrule
\multicolumn{4}{@{}l}{\emph{Conditions, first match in this order}} \\
Normal & \texttt{sinus rhythm} and \texttt{normal ecg}, and not \texttt{abnormal} & 114,491 & 54,845 \\
LBBB & \texttt{left bundle branch block}, and not \texttt{incomplete left bundle} & 19,693 & 4,643 \\
RBBB & \texttt{right bundle branch block}, and not \texttt{incomplete right bundle} & 27,974 & 7,809 \\
LAFB & \texttt{left anterior fascicular block} & 38,532 & 11,150 \\
LPFB & \texttt{left posterior fascicular block} & 555 & 348 \\
Incomplete LBBB & \texttt{incomplete left bundle} or \texttt{incomplete lbbb} & 4,139 & 2,317 \\
Incomplete RBBB & \texttt{incomplete right bundle} or \texttt{incomplete rbbb} & 5,161 & 2,957 \\
Nonspecific IVCD & \texttt{intraventricular conduction} or \texttt{ivcd} & 6,216 & 4,146 \\
LVH & \texttt{left ventricular hypertrophy} or \texttt{lvh} & 48,375 & 18,084 \\
Catch-all & none of the above & 425,849 & 120,672 \\
\end{longtable}

\begin{table}[!tbp]
\centering
\small
\caption{Procedure codes that identify a CRT implant in MIMIC-IV, with the titles of the MIMIC-IV procedure dictionary. The earliest coded date of a patient is the implant date.}\label{S:tab:crtcodes}
\begin{tabular}{@{}llp{0.62\textwidth}@{}}
\toprule
Version & Code & Title \\
\midrule
ICD-9-PCS & 00.50 & Implantation of cardiac resynchronization pacemaker without mention of defibrillation, total system [CRT-P] \\
ICD-9-PCS & 00.51 & Implantation of cardiac resynchronization defibrillator, total system [CRT-D] \\
\midrule
ICD-10-PCS & 0JH607Z & Insertion of Cardiac Resynchronization Pacemaker Pulse Generator into Chest Subcutaneous Tissue and Fascia, Open Approach \\
ICD-10-PCS & 0JH609Z & Insertion of Cardiac Resynchronization Defibrillator Pulse Generator into Chest Subcutaneous Tissue and Fascia, Open Approach \\
ICD-10-PCS & 0JH637Z & Insertion of Cardiac Resynchronization Pacemaker Pulse Generator into Chest Subcutaneous Tissue and Fascia, Percutaneous Approach \\
ICD-10-PCS & 0JH639Z & Insertion of Cardiac Resynchronization Defibrillator Pulse Generator into Chest Subcutaneous Tissue and Fascia, Percutaneous Approach \\
ICD-10-PCS & 0JH807Z & Insertion of Cardiac Resynchronization Pacemaker Pulse Generator into Abdomen Subcutaneous Tissue and Fascia, Open Approach \\
ICD-10-PCS & 0JH809Z & Insertion of Cardiac Resynchronization Defibrillator Pulse Generator into Abdomen Subcutaneous Tissue and Fascia, Open Approach \\
ICD-10-PCS & 0JH837Z & Insertion of Cardiac Resynchronization Pacemaker Pulse Generator into Abdomen Subcutaneous Tissue and Fascia, Percutaneous Approach \\
ICD-10-PCS & 0JH839Z & Insertion of Cardiac Resynchronization Defibrillator Pulse Generator into Abdomen Subcutaneous Tissue and Fascia, Percutaneous Approach \\
\bottomrule
\end{tabular}
\end{table}

\clearpage
\setcounter{table}{0}%

\section*{Supplementary Methods}

The Supplementary Notes give the settings of the Methods that the main text omits, in the same order. Equations and quantities that the main text defines, such as the normalised error $e_\Omega$, the waveform term $\ell_{\mathrm{ECG}}$ and the training objective of the autoencoder, are used here without repeating them.

\suppsec{Anatomical model}{S:sec:anatomy}

A heart with the 20 shape scores $\boldsymbol{\ell} \in \mathbb{R}^{20}$ of the model of Schuler and Loewe \cite{S:schuler2021ssm} has surface points
\begin{equation}
  \mathbf{x} = \bar{\mathbf{x}} + \sum_{k=1}^{20} \ell_k \sqrt{\lambda_k}\, \mathbf{v}_k,
  \label{S:eq:ssm}
\end{equation}
where $\bar{\mathbf{x}}$ is the mean shape, and $\mathbf{v}_k$ and $\lambda_k$ are the $k$-th mode and its variance. The surface is tagged as base, epicardium, LV endocardium and RV endocardium. Over the atlas, the heart size $h$ is well approximated by a linear function of the scores, $h = h_c + \mathbf{a}^{\top}\boldsymbol{\ell}$, computed by central differences ($\lVert\mathbf{a}\rVert = 3.34$\,mm per standard deviation, almost all of it on the first mode). The RV free wall of the atlas has a constant thickness of 3.01\,mm. We set the RV wall thickness $w$ by moving the epicardial points of the RV free wall towards their endocardial partners, with a smooth transition to the atlas wall between 15 and 25\,mm from the LV endocardium.

The torso atlas gives the height and the log weight of the body as sex-specific linear functions of the 20 torso scores $\boldsymbol{\tau}$, and its pose block places the heart in the chest. The ten ECG electrodes are vertices of the torso template: V1 and V2 at the fourth intercostal space relative to the sternal angle, V4 to V6 from the ribs, and the limb electrodes in the Mason-Likar position on the trunk.

The pose block determines a heart size $h_{\mathrm{body}}(\boldsymbol{\tau}, s)$ for every torso, and the heart's shape scores are projected onto the set where $h_c + \mathbf{a}^{\top}\boldsymbol{\ell}$ equals the target size,
\begin{equation}
  h = h_{\mathrm{body}}(\boldsymbol{\tau}, s) + \delta,
  \label{S:eq:offset}
\end{equation}
where $\delta = 0$ in the main database and $\delta$ is sampled uniformly in $[-6, 6]$\,mm in its extension. Without the offset, the echocardiographic LV size of a patient could only be matched by distorting the shape of the heart. In the autoencoder, $h_{\mathrm{body}}$ is the linear function of the torso scores in \eqref{S:eq:heartsize}.

The atlas surface is remeshed with MMGS, filled with TetGen \cite{S:tetgen} and remeshed with MMG3D \cite{S:dapogny2014mmg}, with a target edge length of 1.0\,mm (minimum 0.5, maximum 1.5\,mm, Hausdorff parameter 0.1\,mm, gradation 1.5). The rule-based fibres of Bayer et al.\ \cite{S:bayer2012fibers} have sheet angles of zero and give at each node an orthonormal frame of the fibre direction $\mathbf{f}$, the cross-fibre direction within the wall $\mathbf{s}$ and the transmural direction $\mathbf{n}$.

\suppsec{Electrophysiology model}{S:sec:ep}

\subsection*{Activation}

The eikonal equation of the main text is solved on the tetrahedral mesh by the fast iterative method \cite{S:fu2013fim}, implemented in JAX \cite{S:jax} in single precision, with the Purkinje-muscle junctions as initial conditions.

\subsection*{Purkinje network}

Each ventricle has a Purkinje tree grown as a fractal tree on the flattened endocardium \cite{S:sahlicostabal2016purkinje}, as described by \'Alvarez-Barrientos et al.\ \cite{S:alvarezbarrientos2025purkinje}, with branches of 8\,mm, a branching angle of 0.15\,rad and segments of 1\,mm. The endocardium is flattened onto the unit disk by the harmonic map of that work, discretised with the positive mean-value weights of Floater \cite{S:floater2003mvc} in place of the finite element Laplacian, which guarantees a map without folded triangles. In addition to the repulsion between branches, each branch is repelled from the initial branch of its tree with a weight of 0.5 that decays with the distance $d_{\mathrm{init}}$ to the initial branch as $\exp(-d_{\mathrm{init}}/10\,\mathrm{mm})$. A branch that collides with another branch merges into it, unless the other branch is the trunk or a fascicle, and the junction at the collision is kept. The roots of both trees are fixed vertices of the endocardium of the atlas mean shape, on either side of the upper septum, 4.8\,mm (LV) and 5.4\,mm (RV) below the basal plane and 6.0\,mm apart, where the left and right bundle branches leave the His bundle. The vertices follow the shape deformation to every heart, and each trunk grows from its root towards the deepest endocardial point of the same ventricle. The LV tree starts with a trunk of length $L_{\mathrm{LV}}$ towards the apex, which splits into two fascicles of lengths $L_{1}$ and $L_{2}$ at angles $\alpha_{\mathrm{LV}} \mp \Delta_{\mathrm{LV}}/2$. The RV trunk grows towards the RV apex with a length equal to a fraction $r_{\mathrm{RV}}$ of the straight distance from the root to the apex. The first fascicle of the RV tree, the moderator band, is aimed from the end of the trunk at a landmark on the RV free wall, with a length equal to a factor $m_{\mathrm{RV}}$ times the surface path to the landmark. The landmark is the RV endocardial vertex farthest from the LV endocardium among those more than 20\,mm from the LV and at 55 to 65\% of the RV depth below the base. A second fascicle of length $L_{\mathrm{RV}}$ leaves the end of the trunk at the angle $\alpha_{\mathrm{RV}} + \Delta_{\mathrm{RV}}/2$, where only the sum of the two parameters enters the geometry. Each Purkinje-muscle junction penetrates the wall along the endocardial normal, by $\min(p_{\mathrm{LV}}, 0.8\, w_{\mathrm{loc}})$ in the LV and by $p_{\mathrm{RV}}\, w_{\mathrm{loc}}$ in the RV, where $w_{\mathrm{loc}}$ is the local wall thickness, and is coupled to the four nodes of the tetrahedron that contains its end.

Conduction in the Purkinje network is the same for both ventricles, called $v_P$. The coupled activation is computed as the fixed point of the two eikonal problems of \'Alvarez-Barrientos et al.\ \cite{S:alvarezbarrientos2025purkinje} with the fast iterative method, without junction delay. The LV root starts at $\max(d, 0)$ and the RV root at $\max(-d, 0)$, where $d = t_{\mathrm{LV}} - t_{\mathrm{RV}}$ is the interventricular delay, and the iteration stops when no activation time changes (relative and absolute tolerance $10^{-12}$), with at most 200 iterations. Table~\ref{S:tab:params} gives the ranges of the 17 activation parameters, the RV wall thickness, the heart size and the eight repolarisation parameters.

\begin{table}[t]
\caption{Parameters of the electrophysiology model and their ranges in the simulation database. Velocities in m\,s$^{-1}$, lengths in mm, angles in rad, durations and gradients of the action potential duration in ms.}\label{S:tab:params}
\begin{tabular}{@{}llc@{}}
\toprule
Symbol & Parameter & Range \\
\midrule
$v_f$ & fibre velocity & 0.4--0.8 \\
$v_s$ & cross-fibre velocity within the wall & 0.2--0.45 \\
$v_n$ & transmural velocity & 0.1--0.3 \\
$v_P$ & Purkinje velocity & 1.5--4.0 \\
$L_{\mathrm{LV}}$ & LV trunk length & 5--40 \\
$r_{\mathrm{RV}}$ & RV trunk length, fraction of root-to-apex distance & 0.4--0.8 \\
$m_{\mathrm{RV}}$ & moderator band length factor & 0.7--1.1 \\
$L_1, L_2$ & LV fascicle lengths & 2--50 \\
$L_{\mathrm{RV}}$ & RV fascicle length & 5--40 \\
$\alpha_{\mathrm{LV}}, \alpha_{\mathrm{RV}}$ & fascicle centre angles & $-\pi/4$ to $\pi/3$ \\
$\Delta_{\mathrm{LV}}, \Delta_{\mathrm{RV}}$ & fascicle spread angles & $\pi/6$ to $5\pi/6$ \\
$p_{\mathrm{LV}}$ & LV junction depth & 0--1 \\
$p_{\mathrm{RV}}$ & RV junction depth, fraction of wall & 0--0.5 \\
$d$ & interventricular delay, ms & $-120$ to $120$ \\
$w$ & RV wall thickness & 1.0--3.8 \\
$h$ & heart size (equivalent radius) & body $\pm 6$ \\
\midrule
$\mathrm{APD}_0$ & mean action potential duration & 140--340 \\
$\tau_{\mathrm{rec}}$ & recovery width & 20--100 \\
$\alpha$ & APD shortening per ms of later activation & 0--2.5 \\
$\beta_{\mathrm{ab}}$ & apex-to-base gradient & $-80$ to 40 \\
$\beta_{\mathrm{lv}}$ & RV-to-LV gradient & $-30$ to 70 \\
$\beta_{\mathrm{tm}}$ & transmural gradient & $-130$ to 40 \\
$\beta_{\mathrm{rv,tm}}$ & RV transmural gradient & $-25$ to 85 \\
$\beta_{\mathrm{rv,ab}}$ & RV apex-to-base gradient & $-90$ to 200 \\
\botrule
\end{tabular}
\end{table}

\suppsec{Repolarisation and the 12-lead ECG}{S:sec:repol}

\subsection*{Transmembrane potential}

The five coordinates of the repolarisation gradients are the apex-to-base height below the base plane ($\xi_{ab}$, 0 at the apex and 1 at the base), the RV-to-LV position $\xi_{lv} = d_{\mathrm{RV}}/(d_{\mathrm{LV}} + d_{\mathrm{RV}})$ from the distances to the two endocardia, the transmural position $\xi_{tm} = d_{\mathrm{endo}}/(d_{\mathrm{endo}} + d_{\mathrm{epi}})$, and the two RV-weighted versions $\xi_{rv,tm} = (1 - \xi_{lv})(\xi_{tm} - \tfrac12) + \tfrac12$ and $\xi_{rv,ab} = (1 - \xi_{lv})(\xi_{ab} - \tfrac12) + \tfrac12$ (Fig.~10 of the main text). Table~\ref{S:tab:params} gives the ranges of the eight repolarisation parameters. 

\subsection*{Body-surface potentials}

The intracellular conductivity tensor of the lead-field integral is $\boldsymbol{\sigma}_i = \sigma_{i,t}\, \mathbf{I} + (\sigma_{i,l} - \sigma_{i,t})\, \mathbf{f} \otimes \mathbf{f}$. The lead field $Z_j$ of electrode $j$ is computed with the body surface insulated and referenced to the mean over the electrodes. The level-set regions of the unfitted finite element method \cite{S:cutfem} are coupled by Nitsche's method, with first-order elements, a ghost penalty of 0.1 and element sizes of 0.45\,cm in the heart, 0.8\,cm at the electrodes and 2.4\,cm in the far torso. The conductivities, in mS\,cm$^{-1}$, are 6.0 for blood, 0.5 for the lungs, 2.29 for the torso and 0.4 for fat, the value of Gabriel et al.\ at 10\,Hz reported by Keller et al.\ \cite{S:keller2010}. The myocardium has intracellular conductivities of 3.0 and 0.3 and extracellular conductivities of 3.0 and 1.9 along and across the fibre, which give 6.0 and 2.2 for the bulk myocardium. The torso value of 2.0 in Pezzuto et al.\ \cite{S:pezzuto2017conductivities} lies below the measured range of 2.16--2.41 \cite{S:keller2010}. The amplitude of the simulated ECG is governed by the transverse intracellular fraction $g_{it}/(g_{it}+g_{et})$, and raising the extracellular cross-fibre conductivity $g_{et}$ from 1.2 to 1.9 sets the fraction to 0.136. The value 1.9 is the 68th percentile of the 28 published sets with both transverse values \cite{S:johnston2020bidomain}. The 12 leads follow from the electrode potentials with the Wilson central terminal for V1 to V6, the Einthoven leads I to III and the augmented limb leads. We evaluate the ECG every 1\,ms. All filtering and resampling of the simulated ECG take place in the beat processing of Supplementary Note~\ref{S:sec:surrogate}.

\suppsec{Simulation database and neural surrogate}{S:sec:surrogate}

\subsection*{Sampling plan}

The 32,768 geometries of the main database have 20 torso scores and 20 heart-shape scores from a Sobol sequence mapped through the normal inverse cumulative distribution truncated at $\pm 2.5$, the heart scores projected to the size required by the body, and the RV wall thickness uniform in $[1.0, 3.8]$\,mm. The 64 samples of each geometry come from an independently scrambled 17-dimensional Sobol sequence over the boxes of Table~\ref{S:tab:params}, and the first 32 samples have $d = 0$. The extension of 16,384 geometries with the heart-size offset \eqref{S:eq:offset} follows the main plan with a new seed of the Sobol sequence. The offset $\delta$ of the extension is a stratified Sobol sequence mapped uniformly onto $[-6, 6]$\,mm, and the final heart size is limited to the atlas mean $\pm 3.5$ standard deviations (36.3 to 59.7\,mm), a limit that applies to 150 geometries (0.92\%), whose stored offset is the realised one. Each simulation is run once with the full pipeline (mesh, activation, torso, lead field and ECG), with a fixed action potential ($\mathrm{APD}_0 = 250$\,ms, $\alpha = 1.3$, $\tau_{\mathrm{rec}} = 12$\,ms) that is used only to align the beats. The T waves of the database are computed afterwards from the stored activation times and lead fields, without a new simulation. Each activation is combined with two independent draws of the eight repolarisation parameters, uniform over the ranges of Table~\ref{S:tab:params}, which gives two beats per simulation. We discard simulations whose geometry failed, hearts whose median peak amplitude over their samples exceeds 8\,mV, and single beats above 10\,mV.

\subsection*{Beat representation}

A simulated ECG is decimated to 500\,Hz and low-passed with a fourth-order zero-phase Butterworth filter at 100\,Hz. The beat is centred on the centre of mass of the squared spatial RMS over the QRS complex of the production ECG. The grid has 2\,ms steps up to $+158$\,ms and 4\,ms steps after, and the zero line of a simulated beat is the median of its first ten samples, before the QRS onset.

\subsection*{Surrogate}

We standardise each input over the training set and the output by a mean per sample and a single global scale. Each of the eight residual blocks computes
\begin{equation*}
  \mathbf{x} + W_2\, \mathrm{Dropout}\big(\mathrm{GELU}(W_1\, \mathrm{LayerNorm}(\mathbf{x}))\big)
\end{equation*}
with a dropout rate of 0.1, after a linear layer to width 2048 and before a final layer normalisation and a linear layer to the 2,080 outputs. We train with AdamW \cite{S:loshchilov2019adamw} (learning rate $10^{-3}$, weight decay 0.1), a one-cycle learning-rate schedule \cite{S:smith2019onecycle} with 5\% warm-up, mini-batches of 4,096 beats, gradient clipping at a norm of 1, and bfloat16 mixed precision, for 200 epochs.

Of the main database, 10\% of the hearts form the test set and 10\% the validation set, and of the extension a further 10\% of the hearts form a second test set. The four networks of the final ensemble are trained with the same settings on all hearts with different random seeds, and their outputs are averaged. The ensemble has no held-out score of its own, and we report the accuracy of a single network of the same architecture trained on the training split, and the agreement of the ensemble with full simulations of new people (Supplementary Note~\ref{S:sec:stats}).

\subsection*{Auxiliary networks}

The two auxiliary networks are residual networks of width 512 and depth 6. The QRS-duration network takes the 60 QRS inputs, and its target is the QRS duration of each database beat measured with the detector of Supplementary Note~\ref{S:sec:stats}. The second network predicts the QT interval and the log T-wave peak amplitude from all 68 inputs. Both are trained with a Huber loss (threshold 5\,ms for durations and 0.05 for the log amplitude), AdamW (learning rate $10^{-3}$, weight decay $10^{-4}$, one-cycle schedule with a maximum of $2 \times 10^{-3}$), mini-batches of 4,096 and 40 epochs, with 5\% of the hearts held out.

\suppsec{Physics-based variational autoencoder}{S:sec:vae}

\subsection*{Generative model}

The QT interval and the T-wave peak amplitude of each recording are measured on its median beat (Supplementary Note~\ref{S:sec:stats}). The condition priors $p(\mathbf{z} \mid c)$ are initialised at zero. The 66 decoded parameters are
\begin{equation}
  \boldsymbol{\theta} = (\boldsymbol{\theta}_{\mathrm{EP}}, \theta_{d}, \theta_{w}, \boldsymbol{\tau}, \mathbf{q}, \boldsymbol{\theta}_{T}, \delta),
  \label{S:eq:decoder}
\end{equation}
where $\boldsymbol{\theta}_{\mathrm{EP}}$ are the logits of the 16 conduction and Purkinje parameters, $\theta_d$ is the logit of the interventricular delay, $\theta_w$ is the logit of the RV wall thickness, $\boldsymbol{\tau} \in \mathbb{R}^{20}$ are the torso scores, $\mathbf{q} \in \mathbb{R}^{19}$ are the heart-shape coordinates orthogonal to heart size, $\boldsymbol{\theta}_T$ are the logits of the eight repolarisation parameters, and $\delta$ is the heart-size offset in mm. The condition embedding $\mathbf{e}_c$ has 16 dimensions. The decoder $g_\phi$ consists of three residual networks that share the input $(\mathbf{z}, \mathbf{e}_c, s)$: a network of width 512 and depth 4 for the 57 parameters of the QRS complex, a network of width 256 and depth 3 for the eight repolarisation parameters, and a network of width 128 and depth 2 whose output, multiplied by 3, gives $\delta$ in mm.

A fixed map $\Phi$ turns $\boldsymbol{\theta}$ into the inputs of the surrogate. Each bounded parameter is $\theta^{\mathrm{phys}} = \theta^{\mathrm{lo}} + (\theta^{\mathrm{hi}} - \theta^{\mathrm{lo}})\,\sigma(\theta)$, with the ranges of Table~\ref{S:tab:params}. The heart size is
\begin{equation}
  h = h_{s,0} + \mathbf{h}_s^{\top} \boldsymbol{\tau} + \delta,
  \label{S:eq:heartsize}
\end{equation}
where $h_{s,0}$ and $\mathbf{h}_s$ are the sex-specific coefficients of the database's body-to-heart relation. The 20 heart-shape scores are then $\boldsymbol{\ell} = \mathbf{B}\mathbf{q} + \left((h - h_c)/\lVert \mathbf{a} \rVert\right) \mathbf{u}$, where $\mathbf{u} = \mathbf{a}/\lVert\mathbf{a}\rVert$ and the columns of $\mathbf{B} \in \mathbb{R}^{20 \times 19}$ span the complement of $\mathbf{u}$. The heart size therefore follows the body exactly when $\delta = 0$, and the 19 coordinates $\mathbf{q}$ change the shape at constant size. With $d_{\max} = 120$\,ms, the interventricular delay is
\begin{equation}
  d =
  \begin{cases}
    0 & \text{normal},\\
    d_{\max}\, \sigma(\theta_d) & \text{LBBB and incomplete LBBB},\\
    -d_{\max}\, \sigma(\theta_d) & \text{RBBB and incomplete RBBB},\\
    -d_{\max} + 2 d_{\max}\, \sigma(\theta_d) & \text{all other conditions}.
  \end{cases}
  \label{S:eq:delay}
\end{equation}

\subsection*{Likelihood}

The QRS window $\Omega_Q$ of the normalised error $e_\Omega$ is the record's QRS mask within the first 131 samples (from the QRS onset minus 10\,ms to the QRS offset plus 20\,ms), and the T window $\Omega_T$ covers every sample after the QRS mask up to $\min(598, \mathrm{RR} - 250)$\,ms, which ends the window before the next P wave. The noise levels $\varepsilon_Q$ and $\varepsilon_T$ of $\ell_{\mathrm{ECG}}$ are in units of the record's own root-mean-square amplitude, and both have the prior $\log \varepsilon \sim \mathcal{N}(\log 0.3, 0.5^2)$. In training, $N_{\mathrm{eff}} = 200$ takes the place of the number of samples in the Gaussian likelihood of the QRS window, which would be $131 \times 8 = 1{,}048$ if the residuals of all samples and leads were independent, and patient fits use a separately calibrated value (Supplementary Note~\ref{S:sec:inference}).

The body term of the likelihood is
\begin{equation}
  \ell_{\mathrm{body}} = -\frac{(H - \hat{H}_s(\boldsymbol{\tau}))^2}{2 \cdot 0.04^2} - \frac{(\log W - \widehat{\log W}_s(\boldsymbol{\tau}))^2}{2 \cdot 0.06^2},
  \label{S:eq:lbody}
\end{equation}
where $\hat{H}_s$ and $\widehat{\log W}_s$ are the sex-specific linear functions of the torso atlas, $H$ is in m and $W$ in kg.

In the echocardiographic measurements,  for the LV end-diastolic diameter (LVEDD), the interventricular septal thickness (IVS) and the posterior wall thickness (PW), we measure the same quantities on the simulation meshes, following the chamber-quantification guideline of the American Society of Echocardiography \cite{S:lang2015chamber}: the septal-to-lateral extent of the LV endocardium, and the septal and posterior wall thicknesses, along a line perpendicular to the long axis at 25\% of the base-to-apex distance. A quadratic regression $r_j(\boldsymbol{\ell}, w)$ on the 20 shape scores and the RV wall thickness $w$ predicts each mesh measurement $j$ with residual standard deviation $\rho_j$. We fit the regressions on 1,200 atlas hearts and estimate $\rho_j$ on 240 of them held out. The echo measurement $m_j$ is modelled as the mesh value plus a bias and noise,
\begin{equation}
  \ell_{\mathrm{echo}} = -\lambda_{\mathrm{echo}} \sum_{j} \frac{\left(r_j(\boldsymbol{\ell}, w) + b_j - m_j\right)^2}{2\left(\rho_j^2 + \sigma_{b,j}^2 + \sigma_{m,j}^2\right)},
  \label{S:eq:lecho}
\end{equation}
where $b_j$ is the mean difference between echocardiography and the meshes, $\sigma_{b,j}$ is the uncertainty of that difference, $\sigma_{m,j}$ is the measurement noise of echocardiography, and $\lambda_{\mathrm{echo}} = 10$ is the weight of the term in training. For the diameter we set $b = -6 \pm 2$\,mm: in chronic aortic regurgitation echocardiography reads the LVEDD 6.6\,mm smaller than CMR \cite{S:neisius2020ar}, and the echo-minus-CMR differences in LV end-diastolic volume of $-44$\,mL \cite{S:reyestoledo2026} and of $-33$\,mL for two-dimensional echocardiography in a meta-analysis of 65 studies \cite{S:rigolli2016bias} correspond to 4.5 to 7.7\,mm of diameter at a volume of 107\,mL. In agreement, the mean LVEDD of the atlas hearts is 50.9\,mm against 44.7\,mm in the echocardiograms of the healthy MIMIC cohort. For both walls we set $b = 3.5 \pm 1.5$\,mm, the difference between the healthy MIMIC cohort (septum 10.2 and 10.8\,mm, posterior wall 10.1 and 10.8\,mm in women and men) and the atlas (6.9 and 7.1\,mm). The noise is $\sigma_m = 3$\,mm for the diameter, the repeatability of echocardiography, and 2\,mm for the walls. The wall noise is wider than the repeatability because the atlas varies wall thickness little (standard deviation 0.7\,mm against 1.9\,mm in echocardiography), and a tighter term would let thick-walled records distort the shape.

The QRS-duration term is
\begin{equation}
  \ell_{\mathrm{QRS}} = -\frac{\left(\hat{Q}(\Phi(\boldsymbol{\theta})) - Q\right)^2}{2 \cdot 6^2},
  \label{S:eq:lqrs}
\end{equation}
where $\hat{Q}$ is the QRS-duration network of Supplementary Note~\ref{S:sec:surrogate} and $Q$ the machine QRS duration, both in ms. The term $\ell_{\mathrm{QT}}$ is the sum of the Gaussian log-densities of $\mathrm{QT} \sim \mathcal{N}(\widehat{\mathrm{QT}}, 5^2)$ in ms and $\log A \sim \mathcal{N}(\widehat{\log A}, 0.15^2)$, with both predictions from the second auxiliary network. The anatomical term is
\begin{equation}
  \begin{split}
  \ell_{\mathrm{anat}} = {} & -\tfrac{1}{2}\lVert \boldsymbol{\tau} \rVert^2 - \tfrac{1}{2}\lVert \mathbf{q} \rVert^2 - \frac{\delta^2}{2 \cdot 5^2} - 100 \left[ (\lVert\boldsymbol{\tau}\rVert - 5.5)_+^2 + (\lVert\boldsymbol{\ell}\rVert - 5.5)_+^2 \right] \\
  & - 10 \sum_{k} (|\theta_k| - 6)_+^2 - 10\, (|\delta| - 6)_+^2,
  \end{split}
  \label{S:eq:lanat}
\end{equation}
where $(x)_+ = \max(x, 0)$ and the sum over $k$ runs over the 18 logits of the conduction parameters, the delay and the RV wall, and the eight logits of the repolarisation parameters. The radius penalties keep the decoded anatomy within the radius of the database designs, where the surrogate was trained. We found that bounding each score separately is not sufficient, since an earlier version placed every record at a radius of 10 to 12 and obtained apparently better fits from the surrogate's extrapolation that full simulations did not reproduce. The prior on $\delta$ has a standard deviation of 5\,mm, slightly narrower than the spread of heart size that the body does not explain in MIMIC. In the 4,087 held-out records of the earlier per-record fit described below, all with an echocardiogram within 7 days, the mesh-minus-echo LVEDD has a standard deviation of 7.2\,mm after removal of the predictive spread of the fits, which after removal in quadrature of an echocardiographic measurement error of 3\,mm and division by the change of 1.1\,mm in LVEDD per mm of heart size corresponds to 5.9\,mm of heart size. We use the slightly narrower value of 5\,mm. The soft wall at $\pm 6$\,mm is the range of the heart-size extension of the database. The log-likelihood of a record also contains the noise priors $\log p(\varepsilon_Q) + \log p(\varepsilon_T)$.

\subsection*{Encoder and training}

The log-variance output of the encoder is clipped to $[-8, 4]$, and the expectation in the training objective is estimated with one reparameterised sample per record \cite{S:kingma2014vae}. The QRS terms are evaluated with the repolarisation parameters detached, and the T-wave, QT and T-amplitude terms are evaluated on a second surrogate pass with the 60 QRS inputs detached, and these terms therefore train only the repolarisation head of the decoder. A first version with a single decoder and the T-wave term on the shared pass fitted the QRS complex of held-out recordings with a median normalised error of 0.54, against 0.25 with the separated heads.

Training starts with 30 warm-up epochs in which the encoder and the decoder regress the posterior means of an earlier per-record Hamiltonian Monte Carlo fit, available for 13,289 training records. The earlier fit sampled the QRS complex of 20,682 records with a QRS-only surrogate trained on a previous version of the database, with 58 parameters (the conduction and Purkinje parameters, the delay, the RV wall, the torso scores, the heart-shape coordinates and a noise level), $N_{\mathrm{eff}} = 20$, and conditioning on height, weight and echocardiographic LV cavity size and wall thickness. Four chains per record, started at delays of $-60$, 0 and $+60$\,ms and at a random delay, took 300 Adam steps and then Hamiltonian Monte Carlo steps with 48 leapfrog steps, two warm-up windows of 200 and 150 iterations with dual-averaging step-size adaptation (target acceptance 0.8) and a diagonal mass matrix, and 600 sampling iterations. All records were sampled as one batch on one NVIDIA GeForce RTX 5090 in 2.4\,h. The warm-up loss is the mean squared error of the logits divided by 57, with the delay compared in ms in units of 60\,ms after clipping to the sign of the condition, and the repolarisation logits are pulled towards the centre of their box with a weight of 0.01. Then follow 40 epochs of the training objective, with $\beta$ ramped linearly from 0.1 towards 1 over 50 epochs, which stops training at $\beta = 0.8$. We use AdamW \cite{S:loshchilov2019adamw} with a learning rate of $10^{-3}$, a weight decay of $10^{-5}$, a one-cycle schedule with 5\% warm-up over both stages, mini-batches of 256 records and gradient clipping at a norm of 10. The held-out set contains every patient of the earlier generator's test set and 20\% of the remaining patients, drawn with a fixed seed.

\subsection*{Generation}

Generated people are weighted with $\lambda_{\mathrm{echo}} = 1$ in \eqref{S:eq:lecho}, and the ECG is not used, since the ECG is the quantity being generated. The people shown in Fig.~2 of the main text are conditioned on the held-out patient of their condition and sex closest to the median of that group in standardised height, log weight, LV cavity and LV wall, and the 50 people per condition of its bottom row each on a random held-out patient of the condition (half women). The held-out patients are those of the autoencoder's patient split among the 20{,}682 recordings with height, weight and echocardiography. The real ECGs drawn with each generated ECG are the 20 held-out recordings, of any condition and sex, that minimise $N_{\mathrm{eff}} e^2/(2\varepsilon^2) + (Q_{\mathrm{gen}} - Q_{\mathrm{rec}})^2/(2 \cdot 6^2)$ with $N_{\mathrm{eff}} = 20$ and $\varepsilon = 0.3$, where $e$ is the normalised error of the eight independent leads from $-100$ to $+500$\,ms with the recorded beat in the denominator, without gain or time shift, and $Q$ the QRS duration of Supplementary Note~\ref{S:sec:stats}.

\suppsec{Inference for individual patients}{S:sec:inference}

\subsection*{Posterior sampling}

In the patient posterior of the main text the QRS-duration term has weight $w_Q = 1$ and the echo term $\lambda_{\mathrm{echo}} = 1$. Unlike in training, no gradient path is cut, which lets the T wave inform every parameter, and the QT and T-amplitude terms are left out. On rung 3 of the synthetic patients the 20 shape scores are observed with a standard deviation of 0.1 and the RV wall thickness with 0.1\,mm, and on rung 4 the 20 torso scores with a standard deviation of 0.1.

All chains of all patients and rungs run as one batch on a GPU. Each chain starts from the encoder's mean for the patient's ECG, perturbed by Gaussian noise of standard deviation 0.3, and from the encoder's noise levels clipped to $[0.05, 2]$, and is moved by 200 steps of Adam \cite{S:kingma2015adam} with a learning rate of 0.05 on the negative log posterior. Each Hamiltonian trajectory has 16 leapfrog steps, and the step size of each chain is jittered uniformly by $\pm 20\%$ at every iteration. Warm-up runs in two windows of 300 iterations. In both windows the step size is adapted by dual averaging towards an acceptance rate of 0.8, with the constants of Hoffman and Gelman \cite{S:hoffman2014nuts} ($\gamma = 0.05$, $t_0 = 10$, $\kappa = 0.75$). After the first window a diagonal inverse mass matrix is set to the variance of the second half of the window, shrunk towards $10^{-3}$ with weight $5/(n + 5)$ for $n$ stored states. We then run 600 sampling iterations and keep every twelfth state. We compute the potential scale reduction factor $\hat{R}$ \cite{S:gelman1992rhat} of every decoded parameter over the chains.

The value $N_{\mathrm{eff}} = 12$ of the patient fits comes from a sweep over $N_{\mathrm{eff}} = 20$, 12, 8 and 5 on 150 synthetic patients with four chains. The 90\% intervals of the conduction parameters covered the truth in 79 to 81\% of cases at 20 and in 85 to 87\% at 12, those of the delay in 81 to 85\% and 86 to 91\%, and those of the repolarisation parameters in 87 to 89\% and 94\%. Lower values did not improve the coverage and increased the fit error (median QRS error 0.22 at 20, 0.32 at 12, 0.41 at 8 and 0.49 at 5), and the fraction of fits with $\hat{R} < 1.1$ rose from 54\% at 20 to 93\% at 12. The number of chains follows from the same study: with four chains the intervals under-covered because the chains settled in separate modes, which we verified by fitting the surrogate's own beats, where the model has no error.

\subsection*{Joint fits of serial ECGs}

For a patient with $E$ ECGs, the log posterior is
\begin{equation}
  \begin{split}
  & \sum_{e=1}^{E} \left[ \log p(\mathbf{z}_e \mid c_{\mathrm{other}}) + \ell^{(e)}_{\mathrm{ECG}} + w_Q \ell^{(e)}_{\mathrm{QRS}} + \tfrac{1}{E}\left(\ell^{(e)}_{\mathrm{anat}} + \ell^{(e)}_{\mathrm{body}} + \ell^{(e)}_{\mathrm{echo}}\right) \right] \\
  & \quad - \sum_{e} \frac{\lVert \boldsymbol{\theta}^{(e)}_{A} - \bar{\boldsymbol{\theta}}_{A} \rVert^2}{2 \cdot 0.05^2} - \sum_{e} \frac{\lVert \boldsymbol{\theta}^{(e)}_{C} - \bar{\boldsymbol{\theta}}_{C} \rVert^2}{2 \sigma_C^2},
  \end{split}
  \label{S:eq:joint}
\end{equation}
where $\mathbf{z}_e$ is the latent code of ECG $e$, $c_{\mathrm{other}}$ the catch-all condition, $\boldsymbol{\theta}^{(e)}_{A}$ the anatomical logits decoded for ECG $e$ (the RV wall logit, the torso scores, the heart-shape coordinates and the size offset), $\boldsymbol{\theta}^{(e)}_{C}$ the 16 conduction logits and the eight repolarisation logits, $\bar{\boldsymbol{\theta}}_{A}$ and $\bar{\boldsymbol{\theta}}_{C}$ their means over the patient's ECGs, and $\sigma_C = 0.5$. The weight $1/E$ makes the anatomical prior, the body and the echocardiography count once per patient. The bounds on the conduction and repolarisation logits of \eqref{S:eq:lanat} apply to every ECG, and each ECG has its own two noise levels.

\subsection*{Refinement with full simulations}

The full-simulation refinement optimises 25 parameters, the 16 conduction and Purkinje parameters, the delay and the eight repolarisation parameters, as logits with a $\mathcal{N}(0, 1.5^2)$ prior. The residual vector contains the normalised waveform residuals over the QRS and T windows, $\sqrt{N_{\mathrm{eff}}}\,(\hat{y}_{tl} - y_{tl})/(\varepsilon \lVert \mathbf{y} \rVert)$ with $\varepsilon = 0.3$ and $N_{\mathrm{eff}} = 20$, the prior, and the QRS-duration residual $\sqrt{w_Q}\,(Q_{\mathrm{model}} - Q_{\mathrm{rec}})/6$\,ms. We minimise the sum of squares by Levenberg-Marquardt iterations with a forward-difference Jacobian (step 0.05 in logit space, and 0.25 for the parameters of the tree geometry, whose ECG changes in 1\,mm segments of the tree), evaluating trust-region steps at several damping values in parallel and keeping the best. The iterations stop when no step improves the objective. Because the objective is rough in the tree parameters, where discrete changes of branches and junctions occur, CMA-ES runs with a population of 24 and an initial step of 0.5 in logit space on the same objective. The CRT patients with electroanatomic maps are fitted by CMA-ES alone, and the MIMIC CRT patients by Levenberg-Marquardt.

\subsection*{CRT patients with electroanatomic maps}

On the first level the heart is one of three atlas hearts built from posterior draws given the ECG and sex. On the second level the heart is one of three atlas hearts built from posterior draws given the ECG, sex and the LV measurements of the patient's own mesh, used in place of echocardiography with tolerances of 1.5\,mm for the LVEDD and 2\,mm for the walls, since they are measured on the mesh and have no echo bias. On the third level the patient's own heart sits in the patient's own torso with the patient's lead field. To morph the atlas heart onto the segmented surfaces, the shape model is first fitted to the labelled epicardial and endocardial surfaces, a Laplacian-regularised non-rigid deformation then brings the atlas surface onto them while keeping its connectivity, region labels and a flat basal plane, with a minimum wall thickness of 2\,mm, and the volume mesh is generated with MMG. The enclosed volume of the morphed heart matches that of the segmentation within 8\,mL in every case with a recorded volume. On every level the 16 conduction and Purkinje parameters and the LV delay, in $[0, 120]$\,ms, are refitted within the parameter box of the database with logits bounded to $[-7, 7]$. The objective is
\begin{equation}
  J = 20 \log e_{\Omega_Q} + \frac{\left(Q_{\mathrm{sim}} - Q_{\mathrm{rec}}\right)^2}{2 \cdot 6^2},
  \label{S:eq:cmaobj}
\end{equation}
where $e_{\Omega_Q}$ is the normalised error of the eight independent leads over the QRS window from $-140$ to $+158$\,ms, and $Q_{\mathrm{sim}}$ and $Q_{\mathrm{rec}}$ are the QRS durations of the simulated and the recorded beat. Up to a constant, $J$ is the negative waveform log-likelihood of the main text with $N_{\mathrm{eff}} = 20$ after maximisation over the noise level, plus the QRS-duration term \eqref{S:eq:lqrs}. Without the QRS-duration term the fitted beats came out 20 to 30\,ms narrower than the recordings. Each fit runs for 40 generations with a population of 24 and an initial step of 0.5. The eight restarts start from the eight draws with the lowest surrogate QRS error among 64 taken at random from all chains of the patient's posterior, given the ECG and sex on the first level and given also the LV measurements on the second and third levels, which gives 24 restarts on each atlas level and 8 on the level with the patient's heart.

\subsection*{CRT patients in MIMIC}

The capture latency of the LV lead, which the offset between the leads absorbs, exceeded 40\,ms in 12\% of patients in one series \cite{S:herweg2010}. We score every combination of RV site, LV site and offset on the offset grid in steps of 20\,ms (positive: LV first) with the objective of the surrogate fits, $N_{\mathrm{eff}} e^2_{\Omega_Q}/(2\varepsilon^2) + (Q_{\mathrm{model}} - Q_{\mathrm{rec}})^2/(2 \cdot 6^2)$ with $N_{\mathrm{eff}} = 20$ and $\varepsilon = 0.3$, against the paced beats after removal of the pacing stimuli (Supplementary Note~\ref{S:sec:data}). To find the modal paced morphology, the recordings are clustered by average linkage on their correlation and cut at $r = 0.8$, and the modal morphology is the largest cluster whose median correlation with the pre-implant beat is at most 0.8, since clusters that resemble the intrinsic beat suggest fusion or loss of capture. As a supplementary check, the configuration is located on the recordings of some days and scored on the others. Recorded paced QRS durations below 80\,ms are taken as failures of the detector and the duration term of that recording is dropped. The ECG of the paced beats uses the repolarisation model with the parameters of the pre-implant fit.

Electrophysiological dyssynchrony is measured on the activation maps before the implant and with the located pacing, as in Bergantin et al.\ \cite{S:bergantin2026crt}. Every node of the mesh is assigned to the septum if both endocardia are nearer than the epicardium, otherwise to the RV free wall if the RV endocardium is nearer than the LV endocardium, and otherwise to the LV free wall. The interventricular delay is the mean activation time of the LV (free wall and septum) minus that of the RV free wall, the septal-to-lateral delay is the mean of the LV free wall minus that of the septum, and the dispersion is the standard deviation of the activation times over the LV and over the LV free wall. The echocardiographic response is the change in LV ejection fraction between the last echocardiogram of the year before the implant and the first 90 to 545 days after, with a response defined as a rise of at least 5 points. We test each metric by Spearman correlation and the area under the ROC curve.

In the supplementary analysis of the seven patients with chest films among the first nine fitted, the pose of the heart in the torso (three rotations and three translations) is fitted jointly with the ECG before the pacing fits, in full simulation, with a prior and bounds of $\pm 2$ standard deviations taken from the spread of the poses in the atlas, and a film term that penalises the distance between the projected cardiac silhouette of the model and the silhouette segmented by FleXray, with a tolerance of 4\,mm per view. Lateral films are registered both as stored and mirrored, and the better orientation is kept, since two of the seven lateral films were stored mirrored.

\suppsec{Data and cohorts}{S:sec:data}

\subsection*{MIMIC-IV}

We use MIMIC-IV-ECHO version 1.0.1 \cite{S:mimicivecho} and MIMIC-CXR-JPG version 2.1.0 \cite{S:mimiccxrjpg}. The record linkage stores the nearest height within 1,095 days and the nearest weight within 90 days of each ECG, from the outpatient measurement table with ICU chart events as a fallback, excluding heights outside 120 to 220\,cm, weights outside 30 to 300\,kg and body mass indices outside 10 to 80\,kg\,m$^{-2}$. From the nearest transthoracic echocardiogram we take the LV end-diastolic diameter, the septal and inferolateral wall thicknesses and the ejection fraction. The machine QRS duration is the difference between the QRS onset and offset reported by the ECG machine.

The 500\,Hz signals are filtered with a second-order Butterworth high-pass filter at 0.5\,Hz and a fourth-order Butterworth low-pass filter at 100\,Hz. R peaks are detected on the spatial root-mean-square (RMS) signal of the leads and refined to the RMS maximum within $\pm 80$\,ms. The median beat is taken over the beats whose correlation with a first median exceeds 0.8, when at least three qualify, aligned on the centre of mass of the squared spatial RMS over the QRS complex and cut from $-140$ to $+598$\,ms around that centre. The zero line is the level of the TP segment, in a window that ends at $\min(\mathrm{end}, \mathrm{RR} - 250\,\mathrm{ms})$. Where no TP segment is found, we use the PR level, the median of the 14\,ms before the QRS mask. The QRS mask runs from 10\,ms before the detected QRS onset to 20\,ms after the offset.

Supplementary Table~\ref{S:tab:statements} lists the statement patterns of each condition and the number of ECGs and patients. A normal ECG also has none of the statements of a paced rhythm or atrial fibrillation. All 690,985 ECGs with a median beat have a machine QRS duration, 37\% have height and weight within 30 days, and 20\% have an echocardiogram with an LVEDD within 7 days. The fits use the measurements within these 30-day and 7-day windows, with LVEDD values outside 20 to 90\,mm and wall thicknesses outside 3 to 30\,mm treated as missing. Machine QRS durations outside 40 to 300\,ms are treated as missing.

\subsection*{Bundle branch block over time}

Controls have at least two normal ECGs at least 180 days apart and never a block or paced ECG, and are matched without replacement. Valve replacement includes transcatheter and surgical procedures. The ECGs within $\pm 2$ years of the diagnosis are fitted, at most 16 per patient.

\subsection*{Cardiac resynchronisation therapy in MIMIC}

The CRT procedure codes are ICD-9-PCS 00.50 and 00.51 and the eight ICD-10-PCS codes of the insertion of a CRT pacemaker or defibrillator generator (Supplementary Table~\ref{S:tab:crtcodes}), which identify 549 patients. Inclusion also requires an LV ejection fraction within one year before and 90 to 545 days after the implant. Of the 54 patients with a complete LBBB, two have paced ECGs that give no median beat. An earlier analysis of nine of these patients, chosen by the quality of the pre-implant surrogate fit, gave a median pre-implant error of 0.29 and a paced error of 0.62. For each patient we fit the complete-LBBB ECG nearest before the implant, or the nearest non-paced ECG, with the last echocardiogram of the year before the implant and the recorded height and weight. All paced ECGs recorded 1 to 800 days after the implant are processed into median beats in the same way, and inclusion requires at least one in the first year.

After the 100\,Hz low-pass filter of the beat processing, a pacing stimulus becomes a narrow biphasic deflection. We detect the deflection as a peak of the spatial velocity (Supplementary Note~\ref{S:sec:stats}) that is at most 16\,ms wide at half its height (a unit impulse through the filter gives 14\,ms), biphasic (net area less than half the absolute area in the lead with the largest deflection over the window) and larger than the velocity anywhere outside its window. Up to three such peaks per beat (atrial, RV and LV stimuli) are replaced by a straight line over $\pm 14$\,ms, which contains 99.9\% of the energy of the filtered impulse, and a beat with a removed stimulus is shifted by the change of its QRS centre of mass, which prevents the stimulus from setting the alignment. Of the 432 paced median beats of the cohort, 220 contained such a stimulus. In the 306 paced beats of the first year after the implant (at most six per patient), 132 contained a stimulus. Without the removal, the QRS detector set its threshold on the stimulus and returned 37 to 67\,ms in 67 of them. After the removal, the QRS durations of the paced beats agreed with the machine values as well as those of the intrinsic beats (bias $+12$\,ms, standard deviation 33\,ms, $r = 0.44$, against $+11$\,ms, 34\,ms and 0.60). Seven paced beats with a detected duration below 80\,ms were kept in the waveform term and left out of the QRS-duration term. We take the frontal and lateral chest radiographs of the first study within a year after the implant and segment them with FleXray \cite{S:butoi2026flexray}. Programmed atrioventricular and interventricular delays are not available as structured data in MIMIC-IV, and the pacing fits therefore estimate both from the paced ECG.

\subsection*{CRT patients with electroanatomic maps}

We refer to the seven patients as CRT002, CRT010, CRT012, CRT015, CRT017, CRT020 and CRT021. All seven have an LV map (97 to 247 points), five have an RV map (41 to 110 points) and six a coronary sinus map (23 to 82 points). CRT002 has the LV map only, and CRT021 has no RV map. The averaged 1\,kHz beat of each ECG is processed like the MIMIC beats, with the zero line on the first 10 samples. The detected QRS durations range from 144 to 173\,ms, and for CRT021 the detector gives 171.6\,ms against the clinical value of 170\,ms.

\suppsec{Metrics and statistics}{S:sec:stats}

\subsection*{Waveform error}

The normalised error $e_\Omega$ is computed with the recorded or target beat in the denominator, without fitting a gain or a time shift. Unless stated otherwise the window is the QRS mask or the T window of the target. For the surrogate we report the median over test beats of the error over the whole beat, the QRS part ($-140$ to $+158$\,ms) and the T part ($+162$ to $+598$\,ms). To check the surrogate where it is used, we simulate generated people in full and compare their full-simulation beats with the surrogate's prediction for the same inputs.

\subsection*{Interval measurements}

The Savitzky-Golay filter of the QRS detector has a window of 7 samples and order 2. The onset is searched backwards and the offset forwards from the peak of the spatial RMS. In the surrogate fits of MIMIC recordings, the observed value in the QRS-duration term \eqref{S:eq:lqrs} is the QRS duration reported by the ECG machine, and the model value is the prediction of the QRS-duration network, whose training target is the duration of the simulated database beat measured with a fraction of 4\% and no sub-sample refinement. The QT interval is measured by the tangent method on the spatial RMS: the T peak is the RMS maximum later than 40\,ms after the QRS offset, the T end is the intersection with zero of the tangent at the steepest descent of the RMS after the T peak, and QT is the T end minus the QRS onset. The T-wave amplitude is the RMS at the T peak. The clinical metrics of generated people are the QRS duration, the frontal QRS axis from the net QRS areas in leads I and aVF, the Sokolow-Lyon index (S in V1 plus the larger R in V5 or V6), the Cornell voltage (R in aVL plus S in V3), the R-wave transition (the first precordial lead with R $\geq$ S), the QT interval and the T-wave axis.

\subsection*{Posterior calibration}

For synthetic patients we also report the contraction, the ratio of posterior to prior standard deviation, where the prior standard deviation comes from decoding draws of the condition prior. For measurements predicted by the fit, the predictive interval includes the model residual and the measurement error. As a baseline without physics, we predict the measurements directly from the ECG, sex and condition with gradient-boosted trees and ridge regression on principal components of the beat \cite{S:pedregosa2011sklearn}, with split-conformal 90\% intervals.

\subsection*{Activation maps}

The atlas mean heart used for comparisons is meshed at 2\,mm, the maps are transferred by barycentric interpolation, and we compute the RMSE and the correlation of the activation times node by node, with time zero at the trigger of the roots, which keeps the delay in the comparison. As a floor we rebuild each true heart from its own parameters with the heart size changed by 0.15\,mm, which remeshes the heart and regrows its trees, and compare its map with the truth. For the CRT patients, each NOGA point is matched to the corresponding surface of the model heart (LV endocardium, RV endocardium or epicardium for the coronary sinus), above the basal cut. Atlas hearts are aligned to the patient's heart by an iterative closest-point registration of the tagged surfaces, without scaling. In addition to the correlation, we report the RMSE after removing a free offset per map, the transseptal time (earliest LV time minus earliest RV septal time, the RV septum taken as the RV nodes within 15\,mm of the LV) and the LV total activation time. Across restarts we report the medoid, the restart whose centred LV activation at the NOGA points has the smallest summed RMS distance to the other restarts. Agreement over all points is summarised by the Bland-Altman bias and limits of agreement \cite{S:blandaltman}, with one offset per patient shared by all maps.

\subsection*{Phenome-wide association}\label{S:sec:phewas}

Diagnoses are mapped from ICD-9-CM and ICD-10-CM to PhecodeX and rolled up to their parent codes. A patient is a case when the phecode appears in any admission. Controls exclude patients with any code of the same phecode family, and sex-specific phecodes are analysed in that sex only. Each parameter is winsorised at 0.5 and 99.5\% before standardisation, and Firth's penalty is used for fits that diverged, did not converge or showed quasi-separation. In Fig.~6 of the main text, parameters that come in groups (the torso and heart-shape modes and the six layout parameters of each Purkinje tree) are shown by the member with the largest $|z|$.

As sensitivity analyses we decode the parameters with the condition set to the catch-all class, restrict cases to admissions within 365 days of the ECG, and add the body-mass index as a covariate. The sensitivity analyses were run with the torso modes pooled over both sexes, against a main analysis with the same pooling, in which 634 phecodes had at least one Bonferroni-significant parameter (8,602 significant parameter--phecode pairs). With the parameters decoded under the catch-all condition, 648 phecodes were significant, 608 of the 634 remained significant, the $z$ statistics correlated with those of the main analysis with a Spearman coefficient of 0.83, and 95.9\% of the significant pairs kept their sign. Restricting cases to admissions within 365 days of the ECG gave 594 significant phecodes (Spearman coefficient 0.83, 99.4\% of signs kept), with effect sizes larger by a median factor of 1.26. Adding the body-mass index in the 70,210 patients with a recorded value gave 437 significant phecodes (Spearman coefficient 0.89, 99.0\% of signs kept), with effect sizes smaller by a median factor of 0.86.

\subsection*{Parameters before diagnosis}\label{S:sec:incident}

For LBBB and RBBB we also exclude the patients whose index ECG already shows the block, and for every disease the patients without an admission after time zero. For death the event is the date of death. Sex-specific codes are analysed in that sex only. The Cox models use Breslow ties and standardised features winsorised at 0.5 and 99.5\%. The winsorising and standardisation use the whole cohort, and the principal components of the beat are computed on the training records of the autoencoder, both before the cross-validation and without the outcomes. The machine measurements of the reference model are heart rate, P duration, PR, QRS, QT, QTc and the P, QRS and T axes. For the 12 endpoints of Fig.~7 of the main text the penalty is chosen from $\{10^{-3},10^{-2},10^{-1},1\}$ by the partial likelihood on a 20\% validation split of each training fold, and for the other analyses it is fixed at $10^{-2}$, the value chosen most often. The hazard ratios come from unpenalised models, with Wald intervals and Benjamini--Hochberg control over parameters and endpoints. The forward selection picks up to five of the 31 named parameters (the 16 conduction and Purkinje parameters, the delay, the RV wall, the eight repolarisation parameters and five size parameters, namely the heart size, its offset $\delta$, the LVEDD and the septal and posterior wall thicknesses, excluding the torso and heart-shape modes) on top of age, sex and heart rate, and we also report its out-of-fold C. For the cross-endpoint comparison, we also compute Harrell's C of each endpoint's model for every other endpoint. To separate shared physiology from comorbidity, we repeat the comparison in the patients never coded with the disease of the model, and compare the gain in C from the parameters of that model with the gain from the target endpoint's own model. The likelihood-ratio test of the phenome scan has 70 degrees of freedom. The chemistry adjustment of the Purkinje velocity uses serum potassium, total calcium, creatinine and glucose, each the value closest to the ECG between 7 days before and 1 day after it, and adds log creatinine, potassium, calcium and glucose to the reference model. The analysis is limited to the 62,770 patients with potassium, calcium and creatinine, and a missing glucose is set to the median.

\suppsec{Implementation}{S:sec:impl}

Meshes are handled with PyVista \cite{S:sullivan2019pyvista}, and NumPy \cite{S:harris2020numpy} and SciPy \cite{S:virtanen2020scipy} are used throughout. PyTorch version 2.11 was used for the training and the GPU sampling, and version 2.14 for the CPU fits. The record linkage uses DuckDB \cite{S:duckdb}. All simulations use one version of the code: PurCA (commit addeddf), purky (bc97940), forma (b423085), mish (7737df2) and cutfem-leadfield (04b62e8), with NGSolve 6.2.2606 and ngsxfem (4f1ca27).

Each surrogate network takes 88\,min for 200 epochs on all hearts, and the autoencoder 69\,min. The posterior sampling of the synthetic and MIMIC patients ran on GH200 GPUs and on the RTX 5090, and the full simulations of generated people, the joint fits and the CRT fits on CPUs. With 8 chains per patient, half the number used in the patient fits, posterior sampling of one MIMIC patient on three rungs takes 4.2\,s on the RTX 5090 when 4,087 patients are sampled as one batch. From mesh generation to ECG, a generated person takes a median of 248\,s (interquartile range 226 to 276\,s) on 4 CPU threads of an Apple M2 Ultra. The full-simulation refinement of a pacing patient takes a median of 14\,min on 6 CPU threads, and one CMA-ES restart of a CRT fit (961 simulations) a median of 9.5\,min with 12 simulations in parallel.

\renewcommand{\refname}{Supplementary References}
\phantomsection\label{S:refs}

\end{document}